\documentclass{article}

\usepackage{microtype}
\usepackage{graphicx}
\usepackage{subcaption}
\usepackage{booktabs}
\usepackage{hyperref}

\usepackage[preprint]{icml2027}   

\makeatletter
\renewcommand{\printAffiliationsAndNotice}[1]{\global\icml@noticeprintedtrue%
  \stepcounter{@affiliationcounter}%
  {\let\thefootnote\relax\footnotetext{\hspace*{-\footnotesep}\ificmlshowauthors #1\fi%
      \forloop{@affilnum}{1}{\value{@affilnum} < \value{@affiliationcounter}}{
        \textsuperscript{\arabic{@affilnum}}\ifcsname @affilname\the@affilnum\endcsname%
          \csname @affilname\the@affilnum\endcsname%
        \else
          {\bf AUTHORERR: Missing \textbackslash{}icmlaffiliation.}
        \fi
      }.%
      \ificmlshowauthors\else
        { }Correspondence to: Anonymous Author \textless{}anon.email@domain.com\textgreater{}.
      \fi

      \ \\
      \Notice@String
    }
  }
}
\makeatother

\usepackage{amsmath}
\usepackage{amssymb}
\usepackage{mathtools}
\usepackage{amsthm}
\usepackage{xcolor}
\usepackage{multirow}
\usepackage[capitalize,noabbrev]{cleveref}

\newcommand{\para}[1]{\par\noindent\textbf{#1}\enspace}

\icmltitlerunning{Where Do World Action Models Read Language?}

\begin{document}

\twocolumn[
  \icmltitle{Where Do World Action Models Read Language?\\ Instructions Reach the Action Through Video Tokens}

  \icmlsetsymbol{equal}{*}
  \begin{icmlauthorlist}
    \icmlauthor{Jun Liu}{cmu}
    \icmlauthor{Yixun Hu}{princeton}
    \icmlauthor{Weihao Zeng}{gdm}
    \icmlauthor{Zhenjiang Fan}{stanford}
    \icmlauthor{Dajie Sun}{berkeley}
    \icmlauthor{Zhenglun Kong}{harvard}
    \icmlauthor{Peiyan Dong}{mit}
    \icmlauthor{Wenbin Zhang}{fiu}
    \icmlauthor{Geng Yuan}{uga}
    \icmlauthor{Xue Lin}{neu}
    \icmlauthor{Yanzhi Wang}{neu,embodyx}
    \icmlauthor{Dong Huang}{cmu}
  \end{icmlauthorlist}
  \icmlaffiliation{cmu}{Carnegie Mellon University}
  \icmlaffiliation{princeton}{Princeton University}
  \icmlaffiliation{gdm}{Google DeepMind}
  \icmlaffiliation{stanford}{Stanford University}
  \icmlaffiliation{berkeley}{University of California, Berkeley}
  \icmlaffiliation{harvard}{Harvard University}
  \icmlaffiliation{mit}{MIT}
  \icmlaffiliation{fiu}{Florida International University}
  \icmlaffiliation{uga}{University of Georgia}
  \icmlaffiliation{neu}{Northeastern University}
  \icmlaffiliation{embodyx}{EmbodyX Inc}
  \icmlkeywords{world action models, robot policies, interpretability, language grounding}

  \vskip 0.3in
  {\centering
    \includegraphics[width=\textwidth]{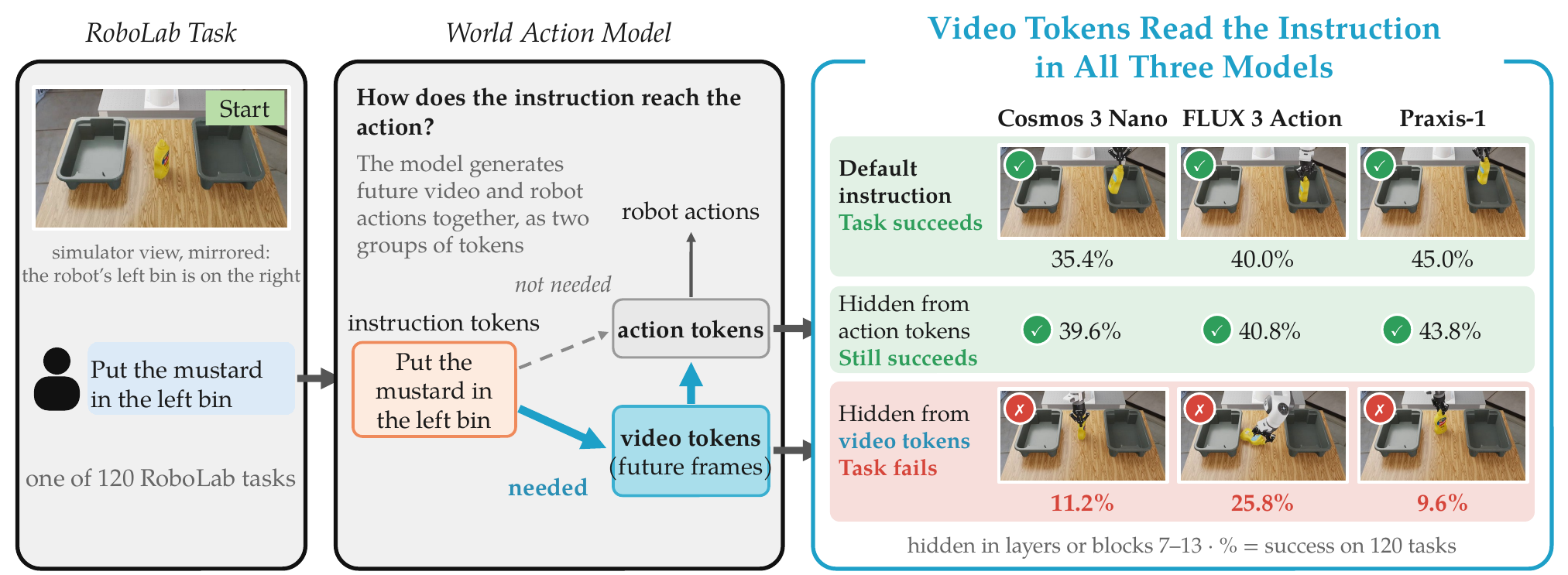}
    \captionof{figure}{Where three world action models read the instruction. \emph{Left:} MustardInLeftBin, one of the 120 RoboLab tasks, with its default instruction, seen from a simulator camera that is not a policy input and shows the robot's left bin on the right. \emph{Middle:} A world action model generates video tokens and action tokens together, so the instruction could reach the action through the video tokens or be read by the action tokens directly. \emph{Right:} The end of one episode of this task for each policy, with the default instruction and with the instruction tokens hidden from the attention queries of the video tokens in layers 7 to 13 of Cosmos 3 Nano and blocks 7 to 13 of FLUX 3 Action and Praxis-1, and success on the 120 tasks, also when the instruction is hidden from the queries of the action tokens instead (\cref{tab:others}). For Praxis-1 the action queries are the cross-attention layers of the action expert that read encoder blocks 7, 9, 11, and 13.}
    \label{fig:overview}
  \par}
  \vskip 0.2in
]

\printAffiliationsAndNotice{}

\begin{abstract}
World action models generate robot actions together with future video, conditioning both on a language instruction, and we ask where released models use that instruction. On the 120 tasks of RoboLab we combine attention measurements with layer- and query-specific interventions in Cosmos3-Nano-Policy-DROID (Nano), and test the main findings in FLUX 3 Action and Praxis-1. In Nano, action and video queries attend to the instruction mostly in layers 0 to 6, yet hiding the instruction tokens there leaves success at 35\%, whereas hiding them in layers 7 to 13 cuts success from 35\% to 13\% and masking all text after layer 13 has no detectable effect. In layers 7 to 13 the instruction is read by the video queries, since hiding it from them alone cuts success to 11\% while hiding it from the action queries alone leaves it at 40\%, and FLUX 3 Action and Praxis-1 show the same split. Replacing the video states after layer 13 with those computed under another instruction makes Nano and Praxis-1 perform the other task and gives FLUX 3 most of that success, so the instruction reaches the action through the video representations. Interventions on what each layer can read, not head-averaged attention maps, locate where a world action model uses its instruction.
\end{abstract}
\section{Introduction}
\label{sec:intro}

Robot policies built on video world models predict how a scene will evolve and emit actions consistent with that prediction \citep{nvidia2026cosmos3}. The instruction enters such a policy as text that conditions both the predicted video and the action chunk. Whether and where the policy uses that text determines how it behaves when instructions are vague, specific, or missing.

A common first step in answering this question is to read the model's attention: if action tokens attend to the instruction in some layers, those layers are taken to be where language is used. Attention weights, however, are known to be an unreliable account of what a network relies on \citep{jain2019attention,wiegreffe2019attention}, and interventions on attention edges give a more direct test \citep{geva2023dissecting}. We apply both kinds of evidence to world action models and find that in Nano and FLUX 3 they disagree in a specific and reproducible way.

Recent work on vision-language-action policies finds that the instruction is often used less than expected. When the visual scene already identifies the goal, such policies can follow the scene instead of the instruction \citep{fang2026vision,zhan2026stable}, and mechanistic studies find the instruction encoded in their activations yet behaviorally ignored \citep{grant2026features,zhang2026embodied}. We ask where inside a world action model, in which the instruction also conditions a predicted video, the instruction is used.

We study four world action models with released DROID checkpoints \citep{khazatsky2024droid} on the 120 tasks of RoboLab, each of which comes with a default, a vague, and a specific instruction \citep{yang2026robolab}. The full analysis uses the Cosmos 3 Nano policy (Nano) \citep{nvidia2026cosmos3}, whose attention over the text we record at every layer and test with interventions on the prompt and on attention. We repeat the attention measurements, the masks by layer window and query group, and the interchange of video states on FLUX 3 Action \citep{bfl2026flux3action} (FLUX 3) and Praxis-1 \citep{gupta2026praxis1}, and we compare instruction types across these three policies and Cosmos 3 Edge. Paired tests over the 120 tasks reveal the following new insights.
\begin{itemize}
  \item \textbf{Nano depends on the instruction.} Removing the instruction while keeping the rest of the prompt reduces success from 35.4\% to 0.4\%, below the 24.6\% obtained with a vague instruction, and a task-neutral sentence in its place does no better (\cref{sec:iv_empty}).
  \item \textbf{In Nano, instruction length alone does not explain the benefit of specific instructions.} Specific instructions carry 2.1 times as many tokens as default ones and receive 1.5 times the attention. Padding the default instruction with task-neutral sentences to the same length leaves success at 34.6\% against 35.4\%, while the specific instruction raises it (\cref{sec:attn,sec:iv_pad}).
  \item \textbf{In Nano, the instruction acts in middle layers through the video queries, away from where attention peaks.} Action and video queries attend to the instruction almost only in layers 0 to 6, and layers 7 to 13 give it less than 5\% of that mass. Hiding only the instruction tokens in layers 0 to 6 gives 34.6\% against 35.4\% without masking, while hiding the template that follows them in the same layers collapses it. Hiding the instruction tokens in layers 7 to 13 removes most of the instruction's benefit, and masking all text in layers 14 to 35 has no detectable effect (\cref{fig:layers}b, \cref{sec:iv_mask}). The video queries read the instruction there, the policy follows an instruction switched during an episode, and replacing the video states after layer 13 with those of another instruction makes it perform the other task (\cref{sec:iv_queries,sec:iv_switch,sec:iv_med}).
  \item \textbf{The same pathway appears in FLUX 3 and Praxis-1.} In both, hiding only the instruction tokens from the video queries in blocks 7 to 13 lowers success as much as hiding them from all queries (40.0\% to 25.8\% and 45.0\% to 9.6\%), while hiding them from the action queries does not. Replacing the video states after block 13 with those of another instruction gives 45.0\% and 60.0\% on the other task, against 58.1\% and 62.5\% with its own instruction (\cref{sec:others}).
  \item \textbf{In all three policies, missing goal information changes which object is picked.} In Nano, FLUX 3, and Praxis-1, vague instructions raise the number of episodes that handle a wrong object, and most remaining failures occur after the correct object has been lifted (\cref{sec:others,app:fail}).
\end{itemize}
These results make three contributions. First, they identify a pathway through generated video tokens, which is unavailable to policies without a video-generation stream. In Nano's middle layers the instruction reaches the action through the video representations, which carry it after layer 13, while hiding the instruction tokens in the early layers, where attention to it peaks, leaves success at 34.6\%. Second, they give a reusable diagnostic. Masks of the text keys by layer window and by query group, together with graded scaling of the attention on the instruction, separate how much a layer attends to the instruction from how much behavior depends on it, and the protocol transfers to two other architectures. Third, the split between video and action queries recurs in FLUX 3 and Praxis-1 and in Nano's predictions on real-robot DROID recordings, and our evaluation of Nano matches the published success rates of all three instruction types.
\section{Related Work}
\label{sec:related}

\para{Interpreting world action models.}
World action models generate future video and robot actions in one network. Cosmos~3 trains a mixture-of-transformers model to generate video and, after post-training on robot data, to predict actions together with future camera views \citep{nvidia2026cosmos3,liang2025mixtureoftransformers}. FLUX~3 Action updates text, video, and action tokens together in joint transformer blocks \citep{bfl2026flux3action}, and in Praxis-1 an action expert reads by cross-attention an encoder that processes text and video \citep{gupta2026praxis1}. Other work couples language with world models in different ways, conditioning a diffusion world model on language for visual navigation \citep{dong2026language} or pairing a vision-language planner with a world-model controller \citep{tang2026decoupling}. When both video and action queries can attend directly to text, as in Cosmos~3, FLUX~3 Action, and Praxis-1, it remains unclear which queries require this access and at what depth. We address this question through layer- and query-specific interventions and examine whether attention mass identifies where language affects closed-loop behavior.

\para{Language and reasoning in robot policies.}
Several methods add an intermediate step between the instruction and the action, such as coarse action intents \citep{zhong2026acot}, reasoning traces aligned through reinforcement learning \citep{yin2026deepthinkvla}, other reasoning signals \citep{sun2026revisiting}, or trajectories relabeled with language \citep{sumers2023distilling}. Other work strengthens the instruction at inference time by contrasting the policy with and without language \citep{fang2026vision,zhan2026stable}. RoboLab provides vague, default, and specific phrasings of each task, which lets a fixed policy be evaluated under instructions of different detail \citep{yang2026robolab}. Our study measures how three released policies use the instruction they receive, and our guidance experiment (\cref{sec:iv_cfg}) tests one inference-time adjustment of this kind.

\para{Interpreting embodied policies.}
\citet{zhang2026embodied} estimate the causal influence of image regions on the actions of vision-language-action policies by masking them, and find these estimates more faithful than existing interpretability methods. \citet{grant2026features} study several vision-language-action models with activation injection, sparse autoencoders, and probes, and find that the instruction is encoded yet behaviorally ignored when vision identifies the goal. \citet{shi2026vlatrace} trace the representations of $\pi_{0.5}$ and OpenVLA, apply attention knockouts to identify modality-specific control pathways, and probe rollouts for semantic following. \citet{zhang2025knowing} aggregate representations from all layers of a multimodal language model policy and improve over policies that act from the last layer alone. These studies analyze policies whose outputs are actions.

\para{Attention and causal analysis in language models.}
Attention weights can disagree with other measures of feature importance, which questions their use as explanations \citep{jain2019attention,wiegreffe2019attention}. Language models also place large attention mass on a few initial tokens that act as attention sinks \citep{xiao2024sinks}. Knocking out attention edges between token positions in chosen layers has been used to trace how factual information flows through a language model \citep{geva2023dissecting}. We use this kind of layer-selective knockout as the tool and apply it separately to the video and action queries of a world action model.

\section{Experimental Setup}
\label{sec:setup}

\para{Policies.}
The full analysis uses Cosmos3-Nano-Policy-DROID, the 16B Cosmos 3 Nano model with a released DROID checkpoint. Cosmos 3 Edge, FLUX 3 \citep{bfl2026flux3action}, and Praxis-1 \citep{gupta2026praxis1} enter the comparison of instruction types and failures, and FLUX 3 and Praxis-1 also the attention, masking, and interchange analyses (\cref{sec:others}). Cosmos 3 uses a mixture-of-transformers architecture \citep{liang2025mixtureoftransformers} with two towers. The understanding tower encodes the text prompt with causal attention. The generation tower holds the video and action tokens, and at each of its 36 layers its queries attend jointly to the text keys and values and to the generation tokens. For a generation query $q_i$ in one head, the attention weight on key $k_j$ is
\begin{equation}
  \label{eq:attn}
  \alpha_{ij} = \frac{\exp(s_{ij})}{\sum_{j'} \exp(s_{ij'})},
  \qquad
  s_{ij} = \frac{q_i^{\top} k_j}{\sqrt{d}},
\end{equation}
where $d$ is the head dimension and $j$ runs over all text and generation keys. The text is a chat-formatted user turn that contains the instruction followed by a fixed description of the camera views, clip duration, and resolution, and two tokens are appended after it to mark the start of generation. Actions are sampled with four steps under classifier-free guidance \citep{ho2022cfg}, which combines the conditional prediction $v_c$ and the unconditional prediction $v_u$ as
\begin{equation}
  \label{eq:cfg}
  v = v_u + g\,(v_c - v_u)
\end{equation}
with $g = 3$. Each predicted action chunk is executed for 32 control steps before the policy is queried again (\cref{app:setup}).

\para{Benchmark.}
RoboLab-120 contains 120 manipulation tasks in a photorealistic simulator \citep{yang2026robolab}. Each task comes with three instructions: a default one, a vague one that omits object names or attributes, and a specific one that adds them. We run two episodes per task and condition from the task's fixed initial state, so the first query of every episode sees the same observation under all instruction conditions. The two episodes differ only in the policy's sampling noise (\cref{app:setup}). Success is decided by RoboLab's task predicates. We report success rates with 95\% intervals from a bootstrap over tasks \citep{efron1979bootstrap} and compare conditions within tasks with a two-sided sign test on the per-task number of successes.

\para{Instrumentation.}
In Nano we record, at every layer and denoising step of the conditional branch, the softmax attention weights of the generation queries over the text keys (\cref{app:impl}). For all three instruction types the public leaderboard success rates fall inside the 95\% intervals of our measurement (\cref{app:setup}).

\para{Attention measures.}
For a group of queries $Q$ and a segment $S$ of text keys, the \emph{attention mass} $m_S$ at a layer is the sum of the weights in \cref{eq:attn} that fall on $S$, averaged over heads and queries, so that the mass over all keys is one. We report the mass of the noisy action queries and split the text into the first token, which acts as an attention sink \citep{xiao2024sinks}, the chat header, the instruction, the description template, and the appended tokens. Statistics average over the queries within an episode first and then compare instruction types within tasks (\cref{app:setup}). The \emph{first query} of an episode is the cleanest comparison, because the observation is identical across instruction types.
\section{Experimental Results}
\label{sec:results}

\subsection{How Nano's Action Queries Attend to Language}
\label{sec:attn}

\begin{figure*}[t]
  \centering
  \includegraphics[width=\textwidth]{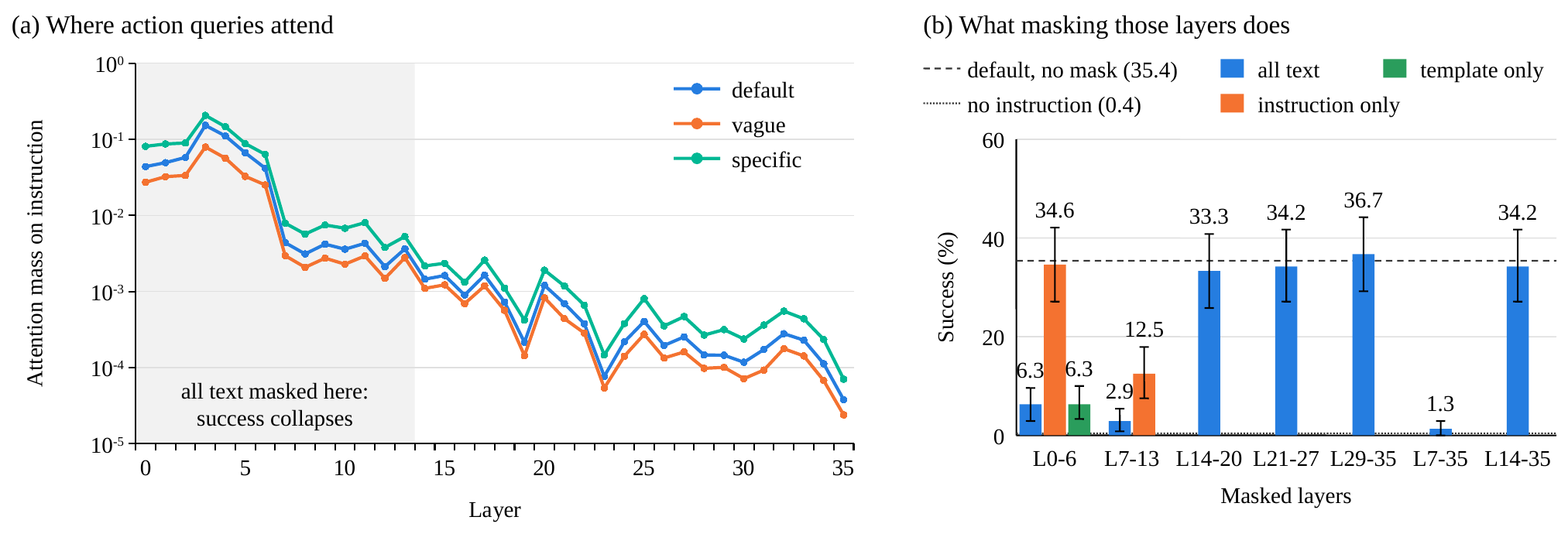}
  \caption{Cosmos 3 Nano. (a) Attention mass that noisy action queries place on the instruction at each generation layer, averaged over tasks and all queries, for the three instruction types (log scale). The shaded region marks layers 0 to 13, where masking all text collapses success. (b) Success rate on all 120 tasks when one seven-layer window, layers 7 to 35, or layers 14 to 35 are masked, for all text after the chat header (blue), for the instruction tokens only (orange), or for the template and appended tokens only (green), with 95\% intervals from a bootstrap over tasks. The dashed line shows the default instruction without masking (35.4\%) and the dotted line the empty instruction (0.4\%).}
  \label{fig:layers}
\end{figure*}

\para{Attention to the instruction peaks in the first seven layers.}
Attention from the noisy action queries to the instruction peaks at layer 3, where it reaches 0.15 of the total attention mass for default instructions, and stays high through layer 6 (\cref{fig:layers}a). Between layers 6 and 7 it falls by a factor of about ten, and in the later layer windows the first token receives on average 93\% to 98\% of all attention that reaches the text (\cref{tab:segments}). Averaged over the layer windows, layers 7 to 13 place about 5\% of the instruction mass of layers 0 to 6 (0.0036 against 0.074). Within layers 3 to 5, instruction tokens receive about three times the share of non-sink text attention that their token count would predict. The profile has the same shape for all three instruction types, and the video and state queries place a similar mass on the instruction in layers 0 to 6 (0.071 and 0.074 at the first query).

\para{Instruction length redistributes attention within the text.}
At the first query, specific instructions contain 2.14 times as many tokens as default instructions and receive 1.46 times the attention mass in layers 0 to 6. Vague instructions contain 0.61 times the tokens and receive 0.55 times the mass (\cref{tab:attn}). Both differences are consistent across tasks (95\% bootstrap intervals for the mass difference: $-0.039$ to $-0.029$ for vague and $+0.030$ to $+0.038$ for specific instructions). The additional mass comes almost entirely from the description template. The combined mass of instruction and template in layers 0 to 6 is 0.28 for default, 0.27 for vague, and 0.29 for specific instructions, so a longer instruction shifts attention within the text without raising the share of attention that the text receives. The two chat header tokens make up 2\% of the non-sink text tokens yet receive 21\% of the non-sink text mass in layers 0 to 6, independent of instruction type.

\begin{table}[t]
  \caption{Instruction length and attention mass of noisy action queries in layers 0 to 6 at the first query of each episode (means over 120 tasks). The template mass falls as the instruction mass rises, so their sum changes little.}
  \label{tab:attn}
  \centering
  \small
  \begin{tabular}{lrrrr}
    \toprule
    Instruction & Tokens & Instr. & Template & Sum \\
    \midrule
    Default & 8.85 & 0.074 & 0.202 & 0.277 \\
    Vague & 5.39 & 0.041 & 0.229 & 0.270 \\
    Specific & 18.94 & 0.108 & 0.181 & 0.290 \\
    \bottomrule
  \end{tabular}
\end{table}

\para{Guidance strength responds to vagueness.}
Classifier-free guidance moves the sample in the direction of the difference between the conditional and unconditional predictions (\cref{eq:cfg}). We measure its size by the relative guidance gap
\begin{equation}
  \label{eq:gap}
  \Delta = \frac{\lVert v_c - v_u \rVert}{\lVert v_c \rVert},
\end{equation}
computed on the action part of the prediction. At the first query and the first denoising step, $\Delta$ is 0.037 for default instructions. Vague instructions reduce it by 12\% (95\% interval 5\% to 19\%, sign test $p = 0.08$), and specific instructions do not significantly change it ($p = 0.93$).

\para{Attention does not separate success from failure.}
Within the same task and instruction type, we compared episodes that succeeded with episodes that failed on every attention and guidance measure above, in the first query, the first five queries, and the full episode. In the first query and the first five queries, no difference survives a Bonferroni correction for the 276 tests. Two differences over the full episode survive it, but a failed episode continues past the point where a successful one ends, so these averages cover different phases of the task (\cref{app:attn}). These measures describe how the model reads the instruction, and we find no evidence that they predict success at the start of an episode.
\subsection{Interventions on Nano}
\label{sec:iv}

We test the picture from \cref{sec:attn} with interventions on the prompt and on the attention of the generation tower in chosen layers. All interventions use the default instruction as their starting point and the same protocol as \cref{sec:setup}.

\begin{table}[t]
  \caption{Success of Cosmos 3 Nano on all 120 tasks (240 episodes per row) with 95\% intervals from a bootstrap over tasks. Pairs give the number of tasks on which the condition has more successes : fewer successes than the default instruction, with the sign-test $p$-value. Masked rows remove all text after the chat header in the listed layers. Instr.\ only rows remove only the instruction tokens, and the Templ.\ only row removes only the template and appended tokens.}
  \label{tab:main}
  \centering
  \footnotesize
  \setlength{\tabcolsep}{3pt}
  \begin{tabular}{lrcc}
    \toprule
    Condition & \% & 95\% CI & vs.\ default \\
    \midrule
    Default & 35.4 & [28.3, 42.5] & \\
    Vague & 24.6 & [17.9, 31.7] & 10 : 28, $p{=}0.005$ \\
    Specific & 43.3 & [35.8, 50.8] & 33 : 15, $p{=}0.013$ \\
    \midrule
    Empty instr. & 0.4 & [0.0, 1.3] & 0 : 58, $p{=}7{\times}10^{-18}$ \\
    Neutral instr. & 0.8 & [0.0, 2.1] & 0 : 57, $p{=}1{\times}10^{-17}$ \\
    Padded & 34.6 & [27.1, 42.5] & 19 : 19, $p{=}1$ \\
    \midrule
    Masked L0-6 & 6.3 & [2.9, 9.6] & 4 : 55, $p{=}2{\times}10^{-12}$ \\
    Masked L7-13 & 2.9 & [0.8, 5.4] & 0 : 55, $p{=}6{\times}10^{-17}$ \\
    Masked L14-20 & 33.3 & [25.8, 40.8] & 14 : 18, $p{=}0.60$ \\
    Masked L21-27 & 34.2 & [27.1, 41.7] & 17 : 18, $p{=}1$ \\
    Masked L29-35 & 36.7 & [29.2, 44.2] & 22 : 17, $p{=}0.52$ \\
    Masked L14-35 & 34.2 & [27.1, 41.7] & 22 : 21, $p{=}1$ \\
    Masked L7-35 & 1.3 & [0.0, 2.9] & 0 : 57, $p{=}1{\times}10^{-17}$ \\
    \midrule
    Instr.\ only L0-6 & 34.6 & [27.1, 42.1] & 18 : 18, $p{=}1$ \\
    Instr.\ only L7-13 & 12.5 & [7.5, 17.9] & 5 : 46, $p{=}2{\times}10^{-9}$ \\
    Instr.\ only L0-13 & 14.2 & [9.2, 20.0] & 7 : 43, $p{=}2{\times}10^{-7}$ \\
    Templ.\ only L0-6 & 6.3 & [3.3, 10.0] & 2 : 53, $p{=}9{\times}10^{-14}$ \\
    \bottomrule
  \end{tabular}
\end{table}

\subsubsection{Removing the instruction}
\label{sec:iv_empty}
We delete the instruction from the prompt and keep the rest of the prompt, including the description template. With this empty instruction, success falls from 35.4\% to 0.4\% (0 : 58 tasks against the default instruction, 0 : 38 against the vague one, \cref{tab:main}). A vague instruction such as ``Plate green fruits'' thus still carries most of the information the policy uses. Replacing the instruction with the task-neutral sentence ``Complete the task.'' gives 0.8\%, no different from the empty instruction (2 : 1 tasks), so the collapse is explained by the missing task content.

\subsubsection{Length versus content}
\label{sec:iv_pad}
Specific instructions are longer than default ones and receive more attention (\cref{sec:attn}). To ask whether the extra length helps by itself, we append task-neutral sentences such as ``Thank you.'' to the default instruction until it matches the token count of the specific instruction for the same task (\cref{app:pad}). The padded instruction succeeds in 34.6\% of episodes, against 35.4\% for the default instruction (19 : 19 tasks, $p = 1$), and below the specific instruction (11 : 27 tasks, $p = 0.014$). The gain from specific instructions comes from the object attributes and actions they add.

\begin{figure}[t]
  \centering
  \includegraphics[width=\columnwidth]{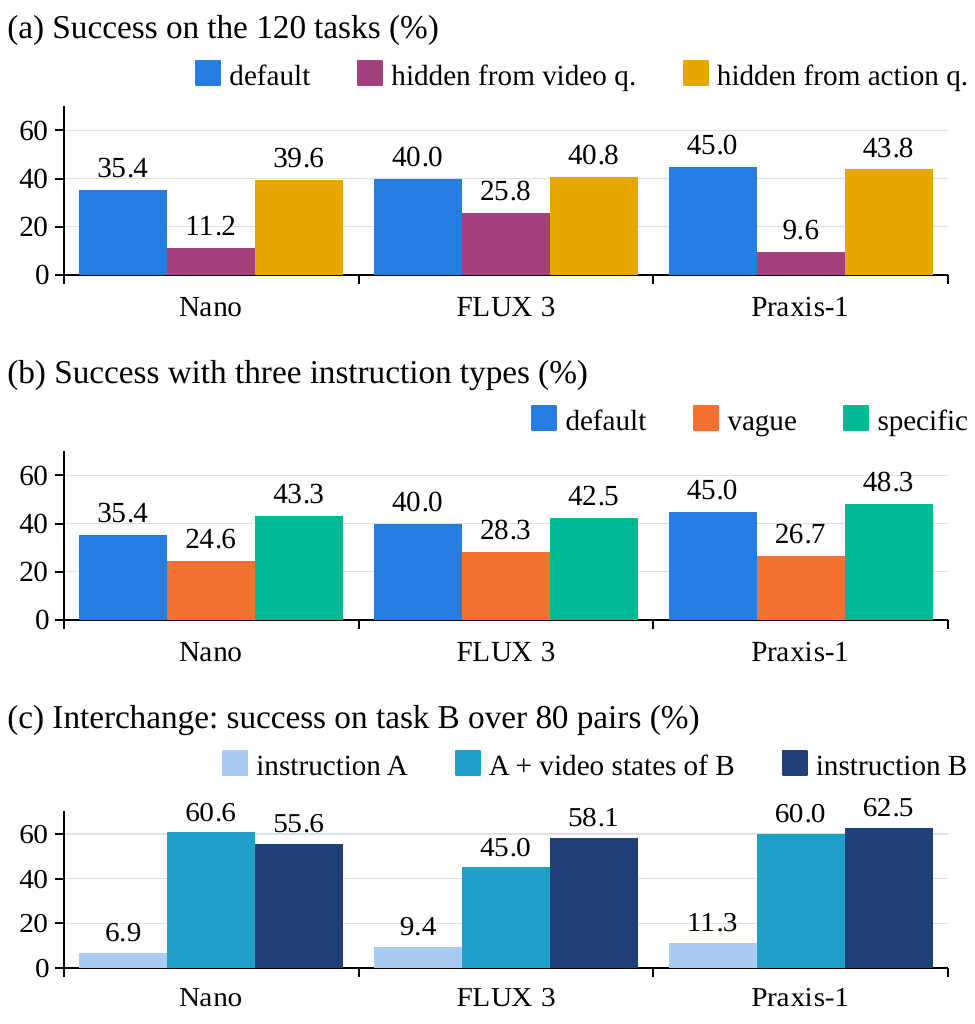}
  \caption{Success of the three policies on the 120 tasks (\cref{tab:others}). (a) With the default instruction and with the instruction tokens hidden from the video or the action queries in window 2, layers or blocks 7 to 13. (b) With the default, vague, and specific instructions. (c) Success on task B over 80 pairs when the policy receives instruction A and the video states after window 2 come from a pass with B, against A or B throughout (\cref{sec:iv_med}).}
  \label{fig:paths}
\end{figure}

\subsubsection{Masking text access by layer}
\label{sec:iv_mask}
To test where the generation tower uses the instruction, we remove its access to the text in selected layers, following interventions on attention edges in language models \citep{geva2023dissecting}. Let $\mathcal{I}$ denote the instruction positions and $\mathcal{T}$ the positions of the template and the appended tokens. In the conditional branch, at each selected layer, we remove a set $S$ of text keys from the softmax in \cref{eq:attn},
\begin{equation}
  \label{eq:mask}
  \tilde{\alpha}_{ij} = \frac{\mathbf{1}[j \notin S]\,\exp(s_{ij})}{\sum_{j'} \mathbf{1}[j' \notin S]\,\exp(s_{ij'})}.
\end{equation}
Unless stated otherwise $S = \mathcal{I} \cup \mathcal{T}$, so the generation queries attend only to the first three text positions (the first token and the chat header) and to the generation tokens. Later we also mask $S = \mathcal{I}$ or $S = \mathcal{T}$ alone. Because the understanding tower is causal, the positions that follow the instruction can carry information about it. The unconditional branch and all other layers are unchanged. Recomputing attention without the mask reproduces the native kernel output to a relative error below $2{\times}10^{-4}$.

Masking layers 0 to 6 reduces success to 6.3\% and masking layers 7 to 35 reduces it to 1.3\% (\cref{tab:main}). These two conditions differ in the number of masked layers as well as in their depth. To separate the two, we mask seven-layer windows of the generation tower in turn (layers 0 to 6, 7 to 13, 14 to 20, 21 to 27, and the last seven layers, 29 to 35, \cref{fig:layers}b).

\para{Text access matters in the first fourteen layers.}
The two earliest windows collapse success to 6.3\% and 2.9\% (11 : 4 tasks between them, $p = 0.12$). The three later windows leave it at the level of the default instruction (all $p > 0.5$, \cref{tab:main}). Masking all of layers 14 to 35 at once also leaves success at 34.2\% (22 : 21 tasks against the default instruction, $p = 1$), far above masking layers 7 to 35 (53 : 0 tasks). The collapse under layers 7 to 35 is therefore explained by the layers 7 to 13 it contains, and success stays at 34.2\% without text access after layer 13.

\para{The instruction tokens are needed in layers 7 to 13.}
The masks above also remove the template and the appended tokens. To isolate the instruction, we mask only the instruction tokens and keep every other text position visible (\cref{tab:main} and \cref{fig:layers}b). Hiding the instruction in layers 0 to 6, where attention to it peaks, leaves success at 34.6\%, against 35.4\% for the default instruction (18 : 18 tasks, $p = 1$). Hiding it in layers 7 to 13 lowers success to 12.5\% (5 : 46 tasks against the default instruction, 5 : 44 against the layer 0 to 6 mask, \cref{fig:app_qual} shows an example), below the vague instruction (24.6\%, 6 : 28 tasks, $p = 2{\times}10^{-4}$). Hiding it in both windows gives 14.2\%, indistinguishable from layers 7 to 13 alone (14 : 9 tasks, $p = 0.40$). The instruction tokens are thus needed in the layers that give them about 5\% of the attention, and they can be removed from the layers that give them the most.

The remaining text positions behave differently in the two windows. In layers 0 to 6, masking all text collapses success while masking the instruction alone leaves 34.6\% (7 : 53 tasks between the two, $p = 8{\times}10^{-10}$). Masking only the positions that follow the instruction, which hold the template and the appended tokens, while keeping the instruction visible also gives 6.3\%. This is indistinguishable from masking all text (6 : 7 tasks, $p = 1$) and far below the instruction-only mask (2 : 51 tasks, $p = 3{\times}10^{-13}$). In these layers the generation tower therefore needs the positions that follow the instruction, and the visible instruction does not substitute for them. In layers 7 to 13 both matter. The instruction-only mask stays above the full mask (12.5\% against 2.9\%, 18 : 4 tasks, $p = 0.004$), so the remaining positions still pass on part of the task. To separate the template text from its position, we move the template before the instruction, which gives 30.0\% without masks (16 : 24 tasks against the default instruction, $p = 0.27$, \cref{app:reorder}). Hiding the template in layers 0 to 6 then gives 27.9\% (14 : 10 tasks against the reordered prompt, $p = 0.54$), whereas hiding the eight tokens that now follow the instruction gives 16.2\% (31 : 6, $p = 4{\times}10^{-5}$). In layers 0 to 6 the generation tower thus relies on the tokens after the instruction, which in both orders include the chat tokens that close the user turn and open the assistant turn.

\subsubsection{Video queries read the instruction}
\label{sec:iv_queries}
Video and action tokens of the generation tower attend to each other in every layer. The video queries give the instruction the same depth profile as the action queries, 0.071 of their attention in layers 0 to 6 and 0.0028 in layers 7 to 13, lower on all 120 tasks (\cref{app:attn}). No single head in layers 7 to 13 stands out either: the largest gives the instruction 0.030 of the attention of the video queries, against 0.28 in layers 0 to 6 (\cref{app:attn}). We hide the instruction tokens in layers 7 to 13 from one group of queries only, the 33 action queries (the state row and the 32 action rows) or the 3{,}060 video queries. Hiding the instruction from the video queries alone lowers success to 11.2\% (4 : 48 tasks against the default instruction, $p = 1{\times}10^{-10}$, \cref{fig:paths}a), as low as hiding it from all queries (12.5\%, 8 : 12 tasks, $p = 0.5$). Hiding it from the action queries alone gives 39.6\% (25 : 12 tasks against the default instruction, $p = 0.047$, and 52 : 2 against the video-query mask). Even in all 36 layers, hiding the instruction tokens from the action queries leaves success at 38.8\% (23 : 14 tasks, $p = 0.19$), while hiding all text from them lowers it to 5.8\% (6 : 54 tasks, $p = 1{\times}10^{-10}$). The policy thus keeps its success when the action queries have no direct access to the instruction tokens, which the video queries read in layers 7 to 13, but the action queries need the other text positions, which in the causal understanding tower can carry information about the instruction. The same pattern appears in predictions on real-robot DROID recordings (\cref{app:droid}).

\subsubsection{Switching the instruction during an episode}
\label{sec:iv_switch}
We next test whether instructions introduced during execution are also read in layers 7 to 13. We pair tasks sharing a scene and initial state but having disjoint target objects. Each episode runs task B and is scored by B's success criterion. The policy receives A's default instruction for the first two action chunks (64 steps), then switches to B's. We retain 80 ordered pairs across 37 B tasks for which B was solved at least once in a separate screening evaluation. Comparisons are counted over the 37 tasks B, averaging the pairs that share one, and \cref{tab:switch} also counts them over the 80 pairs. The B-from-start reference evaluation achieves 55.6\% success on these pairs.

With A throughout, B success is 6.9\%. Switching to B raises success to 56.9\%, matching the B-from-start condition (14 : 15 tasks B, $p = 1$). However, 54 of 160 episodes still lift an A target after the switch, versus 14 with B from the start (23 : 2 tasks B, $p = 2{\times}10^{-5}$). Success without lifting an A target is 40.0\% after the switch, versus 53.8\% with B from the start (9 : 18 tasks B, $p = 0.12$).

Hiding instruction tokens in layers 7 to 13 from step 64 reduces success to 11.2\% (1 : 28 tasks B against the switch condition, $p = 1{\times}10^{-7}$), close to never receiving B's instruction (\cref{tab:switch}). A target of B is lifted in 60 of 160 episodes under the mask, against 134 after the switch alone. Layers 7 to 13 thus read a newly introduced instruction as they read one given from the start.

\subsubsection{Interchanging the instruction}
\label{sec:iv_med}
To test whether the instruction reaches the action through the video representations, we use the 80 pairs of \cref{sec:iv_switch} and give the policy the instruction of A throughout. At every denoising step we also run the conditional forward pass with the instruction of B on the same noisy input, with the text positions of A, and insert parts of it into the pass with A (\cref{app:med}). Replacing the output of layer 13 at the video positions with that of B gives 60.6\% success on B, the level of the instruction of B itself (11 : 9 tasks B, $p = 0.82$, \cref{fig:paths}c, over the 80 pairs in \cref{tab:med_cmp}), against 6.9\% with A alone (29 : 2, $p = 5{\times}10^{-7}$). The same replacement after layer 6 gives 5.6\% (2 : 26 tasks B against B itself), consistent with the instruction entering in layers 7 to 13. Letting the action and state queries read the text keys and values of B in every layer, at all text positions, template and chat tokens included, while the video queries keep those of A, gives 5.0\% (1 : 26). The instruction thus reaches the action through the video representations, which carry it after layer 13, and the action queries follow them rather than their own access to the text. Letting only the video queries read the text of B in layers 7 to 13 gives 59.4\% on B (14 : 11 tasks B against B itself, $p = 0.69$), whereas the same in layers 0 to 6 gives 6.2\% and letting the action and state queries read it in layers 7 to 13 gives 4.4\% (2 : 2 and 1 : 4 tasks B against A alone, \cref{tab:med_objects}).

\subsubsection{Strengthening attention to the instruction}
\label{sec:iv_steer}
Layers 7 to 13 need the instruction tokens, yet they give them a small share of their attention (\cref{sec:attn}). To ask whether this small share limits success, we raise it. In the conditional branch of each selected layer, we multiply the unnormalized attention weights of all generation queries on the instruction tokens by a factor $f$ and renormalize over all keys, as in post-hoc attention steering of language models \citep{zhang2024pasta} (\cref{app:steer}).

In layers 7 to 13, over 480 episodes per condition (\cref{app:setup}), factors of 2, 4, and 8 give 40.2\%, 38.3\%, and 37.1\% (193, 184, and 178 of 480 episodes against 175 for the default instruction, 26 : 15, 24 : 18, and 26 : 22 tasks, $p = 0.12$, $0.44$, and $0.67$, \cref{fig:iv}a), and a factor of 16 gives 31.2\% (150 of 480, 21 : 32, $p = 0.17$), below the factor of 4 (14 : 35, $p = 0.004$, other windows in \cref{app:steer}).
\subsection{Instruction Type Across Four Policies}
\label{sec:others}

\begin{table}[t]
  \caption{Success (\%) on all 120 RoboLab tasks, two episodes per task, with each released DROID checkpoint. Windows 1 and 2 are layers or blocks 0 to 6 and 7 to 13 (\cref{fig:arch}). The action queries of Praxis-1 are the expert cross-attention layers that read encoder blocks 7, 9, 11, and 13. Interchange: success of instruction B when the video states after window 2 or 1 come from a pass with B.}
  \label{tab:others}
  \centering
  \small
  \setlength{\tabcolsep}{3.5pt}
  \begin{tabular}{@{}lccc@{}}
    \toprule
     & Nano & FLUX 3 & Praxis-1 \\
    \midrule
    \multicolumn{4}{l}{\emph{Instruction given}} \\
    \quad Default & 35.4 & 40.0 & 45.0 \\
    \quad Vague & 24.6 & 28.3 & 26.7 \\
    \quad Specific & 43.3 & 42.5 & 48.3 \\
    \midrule
    \multicolumn{4}{l}{\emph{Instruction hidden from}} \\
    \quad all queries, window 2 & 12.5 & 25.4 & 7.5 \\
    \quad video queries, window 2 & 11.2 & 25.8 & 9.6 \\
    \quad action queries, window 2 & 39.6 & 40.8 & 43.8 \\
    \quad all queries, window 1 & 34.6 & 41.2 & 0.4 \\
    \midrule
    Interchange, window 2 / 1 & 60.6 / 5.6 & 45.0 / 10.6 & 60.0 / 13.8 \\
    \bottomrule
  \end{tabular}
\end{table}

To ask whether the dependence on instruction wording is specific to Cosmos 3 Nano, we evaluate three other world action models on the same 120 tasks, Cosmos 3 Edge \citep{nvidia2026cosmos3}, FLUX 3 \citep{bfl2026flux3action}, and Praxis-1 \citep{gupta2026praxis1}. Setup details and the published numbers are in \cref{app:spec_vague}.

Against the default instruction (\cref{tab:others} and \cref{fig:paths}b), vague instructions lower success for Nano (10 : 28 tasks, $p = 0.005$), FLUX 3 (10 : 31, $p = 0.0015$), and Praxis-1 (10 : 38, $p = 6{\times}10^{-5}$), and specific instructions raise it for Nano (33 : 15, $p = 0.013$), against 20 : 20 tasks for FLUX 3 and 25 : 18 for Praxis-1 ($p = 0.36$). Results for Cosmos 3 Edge are in \cref{app:spec_vague}.

\begin{figure}[t]
  \centering
  \includegraphics[width=\columnwidth]{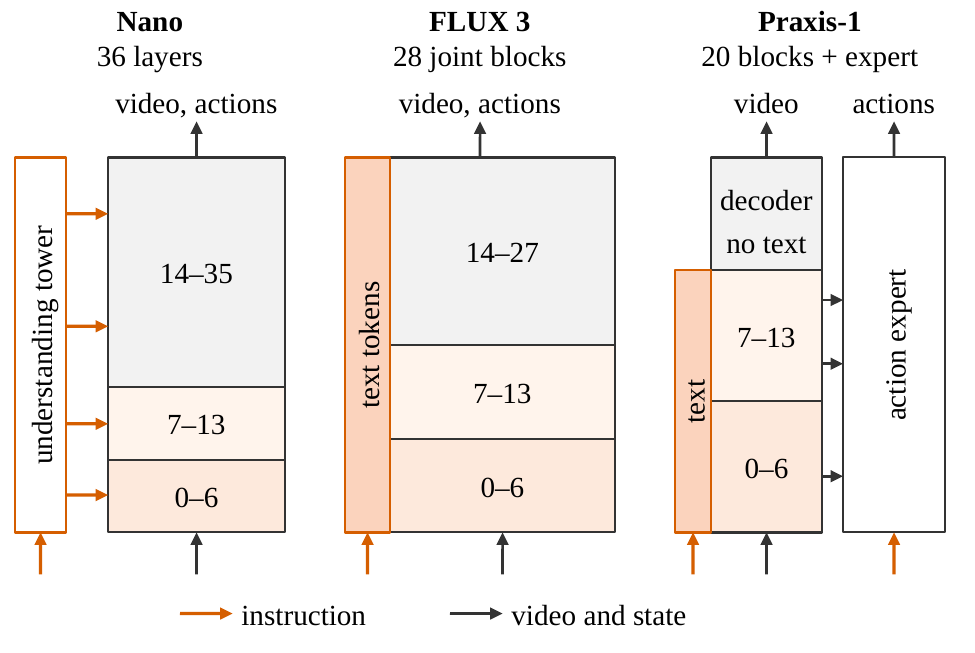}
  \caption{Where each policy reads the instruction, each column drawn to the depth of its policy. In Nano the 36 generation layers attend to the text keys of the understanding tower, in FLUX 3 the text tokens are updated with video and action tokens in all 28 joint blocks, and in Praxis-1 they take part in the 14 encoder blocks, which the action expert reads by cross-attention.}
  \label{fig:arch}
\end{figure}

\para{Text access by layer.}
\Cref{fig:arch} shows where each policy reads the instruction. In FLUX 3, hiding the instruction tokens from all non-text queries lowers success in window 2 (6 : 35 tasks against default, $p = 5{\times}10^{-6}$), while in window 1 it gives 41.2\% against 40.0\% (14 : 13). Hiding them from the video queries alone lowers it as much (13 : 12 against all queries), and hiding them from the action queries alone does not (18 : 16 against default). Other windows are in \cref{app:spec_vague}. In Praxis-1, hiding the instruction from all non-text queries in window 2 lowers success (0 : 60 tasks against default, $p = 2{\times}10^{-18}$), hiding it from the video queries alone lowers it as much (9 : 6 against all queries), and hiding it from the action queries alone gives 43.8\% against 45.0\% (11 : 15). Unlike in Nano and FLUX 3, hiding it in window 1 also lowers success (0 : 65, $p = 5{\times}10^{-20}$). The interchange of \cref{sec:iv_med} after encoder block 13 gives 60.0\% on B, the level of B itself (9 : 12 tasks B, $p = 0.66$), against 11.3\% with A alone (26 : 2), and after block 6 it gives 13.8\% (2 : 26 against B itself). In FLUX 3 the interchange after block 13 gives 45.0\% on B, against 9.4\% with A alone (23 : 1 tasks B) and 58.1\% with B throughout (6 : 10, $p = 0.45$), and after block 6 it gives 10.6\%. Unlike Nano, FLUX 3 also uses the text after block 13, where hiding all text in blocks 14 to 20 lowers success to 27.9\% (\cref{app:spec_vague}).

\para{Where episodes fail.}
\label{sec:fail}
We classify every failed episode from the per-step object poses and the event log of the benchmark (\cref{app:fail}). In all four policies most failures lift a target object (\cref{fig:fail}), so the policy picks the right object and fails afterwards. Vague instructions add failures in which the policy handles only other objects. Summed over the four policies, such failures are more frequent with the vague instruction on 31 tasks and less frequent on 13 ($p = 0.01$, each policy in \cref{app:fail}).
\section{Discussion}
\label{sec:discussion}

\para{Attention mass and causal use.}
In Nano the instruction tokens are needed in the layers that give them little attention, and hiding them where attention to them peaks leaves success at 34.6\% (\cref{sec:iv_mask}). In FLUX 3 the video queries attend to the instruction less than the action queries, yet hiding it from the video queries is what lowers success (\cref{tab:flux_attn}). In Praxis-1 attention and use agree across windows (\cref{app:spec_vague}).

\para{Implications for model design.}
In Nano the instruction reaches the action through video queries in middle layers, and success stays at 39.6\% when it is hidden from the action queries there (\cref{sec:iv_queries}), which suggests testing language conditioning in the video stream. Vague instructions mainly add grasps of wrong objects (\cref{sec:fail}), which makes underspecified instructions a natural target for training data.

\para{Limitations.}
Real-robot data enter through Nano's predictions on recorded DROID episodes (\cref{app:droid}), and FLUX 3 and Praxis-1 are tested in simulation.
\section{Conclusion}
\label{sec:conclusion}

In Nano attention to the instruction peaks in layers 0 to 6, where hiding it leaves success at 34.6\%, while hiding it in layers 7 to 13 lowers success from 35.4\% to 12.5\%. There the video queries read the instruction, the video states after layer 13 carry it to the action, and FLUX 3 and Praxis-1 show the same split. Unlike Nano, Praxis-1 also needs the instruction in blocks 0 to 6 and FLUX 3 also reads text after block 13. Raising Nano's attention to the instruction in layers 7 to 13 does not significantly raise success ($p \geq 0.12$). Interventions on layer access, not head-averaged attention maps, locate where the instruction is used.

\section*{Software and Data}
The instrumentation, intervention, and analysis code, the task and condition lists, and the per-episode results behind every reported number \ificmlshowauthors will be released\else are provided in the supplementary material\fi.

\section*{AI Disclosure Statement}
The authors used a large language model to improve the grammar, clarity, and readability of the manuscript, and to identify errors within the paper. All experimental procedures, data, and results were carried out and verified by the authors.

\section*{Impact Statement}
This work investigates how language information is accessed and used in world action models during action generation. By identifying video tokens as an indirect pathway through which instructions influence action generation, this study provides insights into the internal information flow of language-conditioned world action models. These findings may inform the design and evaluation of more interpretable and reliable embodied AI systems. Potential downstream applications include robotic manipulation and other language-guided autonomous systems. As this work is an empirical study of model behavior, it does not introduce a new deployed system. Future deployment of such systems should account for the reliability and safety of generated actions.

\bibliography{refs}
\bibliographystyle{icml2027}

\newpage
\appendix
\onecolumn
\section{Setup Details}
\label{app:setup}

\para{Prompt and sampling.} The plain-text prompt of \cref{sec:setup} is what the server produces under the official serving command. Actions are sampled with four UniPC steps \citep{zhao2023unipc}. At every step the model makes a conditional prediction from the prompt and an unconditional prediction from an empty caption, which leaves 10 text tokens.

\para{Tasks and seeds.} By the task metadata, 64 tasks are simple, 39 moderate, and 17 complex. For the steering conditions in layers 7 to 13 and for the default instruction we run a second pair of episodes per task (\cref{sec:iv_steer}). With the default instruction the two pairs give 35.4\% and 37.5\% success, a difference of 2.1 points. The public leaderboard reports 36.8\%, 20.6\%, and 39.7\% for the default, vague, and specific instructions, inside the 95\% intervals of \cref{tab:main}.

\para{Attention statistics.} The attention mass of \cref{sec:setup} is
\begin{equation}
  \label{eq:mass}
  m_S = \frac{1}{|H|\,|Q|} \sum_{h \in H} \sum_{i \in Q} \sum_{j \in S} \alpha^{(h)}_{ij}
\end{equation}
over the heads $H$ and the queries $Q$. To separate attention from token count, we also compare a segment's share of the non-sink text mass with its share of the non-sink text tokens. Intervals are 95\% intervals from a bootstrap over tasks \citep{efron1979bootstrap}, and comparisons use sign tests over tasks.

\section{Instrumentation and Masking Details for Nano}
\label{app:impl}

We run the official RoboLab policy server through a wrapper that patches the attention calls of the generation tower and leaves the model code unchanged. A call is treated as a generation-query call when it is non-causal and its key length equals the number of text tokens plus the number of generation tokens. The keys are laid out as text, then video, then action tokens, and the first video frame and the first action row hold the conditioning inputs.

\para{Recording.} We split the generation queries into three groups. The state query is the first action row, which holds the current robot state. The 32 noisy action queries are the action rows to be predicted. The video group consists of 256 queries sampled at random from the eight predicted frames. For each group we store the attention probability on every text token, averaged over heads and queries, and the total mass on each key segment. We record the conditional branch at all 36 layers and all four denoising steps, which gives 144 records per inference call. The hooks read the query, key, and value tensors of a call and return its original output. As a check, we recompute the attention output of the sampled queries from the captured tensors. On four synthetic requests the largest relative error of this recomputation is $1.8{\times}10^{-3}$.

\para{Graph compilation.} The hooks require running the server with graph compilation disabled. To measure what this changes, we query four server configurations with eight synthetic observations: compilation on with a fixed seed (A, the reference), compilation off with the same seed (B), compilation off with the hooks attached and the same seed (C), and compilation on with four different seeds per observation (D). For an action chunk $a$ we compute $\lVert a - a_{\mathrm{A}} \rVert / \lVert a_{\mathrm{A}} \rVert$ separately for the seven joint dimensions and the gripper. The median of this change over the eight observations for B is $2.45{\times}10^{-2}$ for the joints and $0.121$ for the gripper. The median change between two seeds over the 48 pairs in D is $0.110$ and $0.151$. Disabling compilation therefore changes the action chunk by 0.22 and 0.80 times the change between random seeds. Configuration C gives the same ratios as B. This check uses synthetic images only.

\para{Masking.} In each masked layer of the conditional branch, we recompute every generation-query attention call with PyTorch scaled dot-product attention over the keys and values that remain after removing the masked text positions, and we replace the output of the call. This is equivalent to adding $-\infty$ to the logits of the masked keys. The first three text positions (the first token and the chat header) always stay visible. Masking all text removes every later text position, which covers the instruction, the description template, and the two appended tokens. Masking the instruction only removes the instruction positions, which end where the template begins, and masking the template only removes the template and the appended tokens. We locate the template boundary with the model's tokenizer and decode the masked span of every request. In every request of the runs we checked, the first masked position is 3, the decoded instruction span equals the original instruction, and in the template-only runs the masked span begins with the template. In the same checks, the number of modified calls per denoising step equals the number of masked layers, for example 7 for a seven-layer window and 29 for layers 7 to 35, and no request logged an error. With the mask switched off, the recomputation reproduces the output of the native attention kernel to a relative error of at most $1.6{\times}10^{-4}$ in a test run. The attention steering of \cref{sec:iv_steer} uses the same recomputation with the bias of \cref{eq:steer}, and the unconditional branch is never modified.

\para{Protocol.} The first masking window, layers 0 to 6, was set from the attention profile before any masking: the instruction mass of the action queries falls by a factor of about 10 from layer 6 to layer 7 (\cref{sec:attn}). Windows of the same length followed at layers 7 to 13, 14 to 20, and 21 to 27, and the last window covers the last seven layers, 29 to 35. Layer 28 is masked only together with other layers, in layers 14 to 35 and 7 to 35. The attention factors 4 and 16 were run first, and 2 and 8 were added to complete the curve in \cref{fig:iv}a. The 80 switch pairs were fixed from the scene pairing and the separate evaluation before any switch condition was run. We report each comparison with its own two-sided sign test, without a correction for the number of comparisons.

\section{Padded Instructions in Nano}
\label{app:pad}

For each task we append task-neutral sentences to the default instruction until it has the same number of tokens as the specific instruction of the same task, counted with the tokenizer of Cosmos 3 Nano. The candidate sentences are ``Thank you.'', ``Thanks.'', ``Thank you very much.'', ``Thanks a lot for your help.'', ``I appreciate it.'', ``That is all.'', ``That is the whole request.'', and ``Okay.''. They express politeness or the end of the request and name no object, place, or action. We search ordered selections of at most four distinct sentences and keep the one whose length equals the target with the fewest sentences, or the closest one if no selection matches. The final period is left out because the prompt template begins with one. Eight tasks fall into three groups that share a default instruction (three box packing tasks, three can packing tasks, and two hammer tasks), so each group receives one padded version, matched to the mean length of the group's specific instructions. This gives 115 padded instructions for the 120 tasks. \Cref{tab:pad} shows three examples.

The padded instruction has exactly the length of the specific instruction on 113 of the 120 tasks. It is one token longer on three tasks, one token shorter on two, two tokens shorter on one, and nine tokens shorter on ClearOrganicObjects, where four sentences do not reach the 36 tokens of the specific instruction. On average, default instructions have 8.85 tokens, specific instructions 18.94, and padded instructions 18.86. The intervention server replaces the default instruction with its padded version in the conditional prompt only.

\begin{table}[h]
  \caption{Examples of padded instructions, with token counts of the default, specific, and padded instruction.}
  \label{tab:pad}
  \centering
  \footnotesize
  \setlength{\tabcolsep}{3pt}
  \begin{tabular}{p{0.78\columnwidth}r}
    \toprule
    Padded instruction & Tokens \\
    \midrule
    Put the lizards in the bin. \emph{Thank you. Thank you very much} & 7 / 15 / 15 \\
    Put the onion on the plate. \emph{That is the whole request} & 6 / 12 / 12 \\
    Put 2 bananas in the crate. \emph{Thank you. Thanks a lot for your help. That is the whole request} & 7 / 23 / 23 \\
    \bottomrule
  \end{tabular}
\end{table}

\section{Additional Attention Statistics of Nano}
\label{app:attn}

\begin{table}[h]
  \caption{Where the text attention of noisy action queries goes, averaged over all queries and the 120 tasks. The first row gives the first token's share of all text mass. The other rows give each segment's share of the non-sink text mass, with its share of the non-sink text tokens in the first column. Rows without a type are for default instructions. The chat end tokens close the user turn and open the assistant turn, and the masks of \cref{sec:iv_mask} treat them as part of the span after the instruction.}
  \label{tab:segments}
  \centering
  \footnotesize
  \setlength{\tabcolsep}{4pt}
  \begin{tabular}{lrrrrr}
    \toprule
    Segment & Tokens & L0-6 & L7-13 & L14-24 & L25-35 \\
    \midrule
    First token (of all text) & & 0.06 & 0.93 & 0.95 & 0.98 \\
    \midrule
    Chat header & 0.02 & 0.21 & 0.05 & 0.15 & 0.11 \\
    Instruction & 0.10 & 0.19 & 0.13 & 0.15 & 0.08 \\
    Template, view sentence & 0.47 & 0.31 & 0.40 & 0.26 & 0.30 \\
    Template, duration sentence & 0.18 & 0.11 & 0.12 & 0.13 & 0.14 \\
    Template, resolution sentence & 0.15 & 0.09 & 0.09 & 0.09 & 0.12 \\
    Chat end tokens & 0.05 & 0.06 & 0.16 & 0.16 & 0.20 \\
    Appended tokens & 0.02 & 0.02 & 0.05 & 0.06 & 0.05 \\
    \midrule
    Instruction, vague & 0.06 & 0.09 & 0.09 & 0.11 & 0.05 \\
    Instruction, specific & 0.19 & 0.27 & 0.22 & 0.22 & 0.14 \\
    \bottomrule
  \end{tabular}
\end{table}

\begin{figure*}[t]
  \centering
  \includegraphics[width=\textwidth]{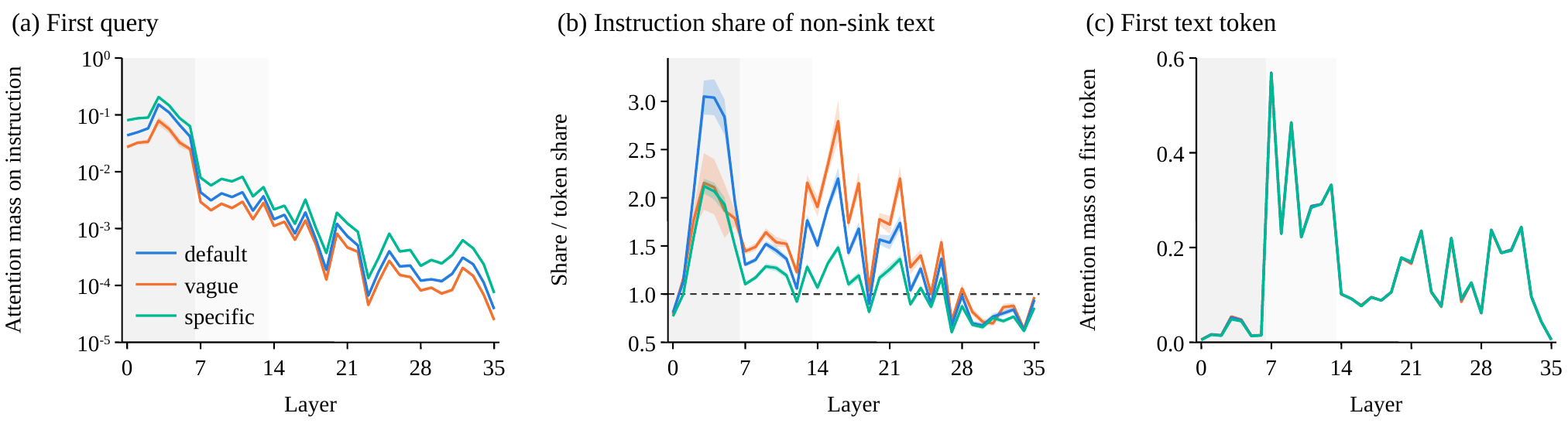}
  \caption{Per-layer attention of noisy action queries of Cosmos 3 Nano for the three instruction types, averaged over the 120 tasks. (a) Mass on the instruction at the first query of each episode with 95\% bootstrap intervals over tasks (log scale). (b) The instruction's share of the non-sink text mass divided by its share of the non-sink text tokens, over all queries, with 95\% bootstrap intervals. The dashed line marks attention in proportion to token count. (c) Mass on the first text token over all queries. Shading marks layers 0 to 6 and 7 to 13.}
  \label{fig:app_layers}
\end{figure*}

\para{Where text attention goes.} \Cref{tab:segments} splits the text attention of the noisy action queries by segment. In layers 0 to 6 the first token takes 6\% of the text mass. The chat header receives 0.21 of the remaining mass with 2\% of the tokens, and the instruction receives 0.19 with 10\% of the tokens, while each template sentence receives less than its share of tokens. In the three later windows it takes on average 93\% to 98\%. Of the remaining mass, the short segments around the caption (chat header, chat end tokens, and appended tokens) receive two to eight times their share of tokens, the instruction receives about its share, and each template sentence receives less. The instruction share of vague and specific instructions rises and falls with their length.

\para{Per-layer profiles.} \Cref{fig:app_layers} shows the layer profiles behind \cref{fig:layers}a. At the first query the profile has the same shape as over all queries, and the bootstrap intervals over tasks are narrow compared with the gap between instruction types. In layers 3 to 5 default instructions receive 2.8 to 3.1 times the share of non-sink text attention that their token count would give. The first token takes little attention up to layer 6 and becomes the main text target at layer 7.

\para{Query groups.} The recordings cover three groups of generation queries: the state row, the 32 noisy action rows, and 256 noisy video queries drawn at random (\cref{app:impl}). \Cref{tab:groups} gives the instruction mass of each group, averaged over the four denoising steps that the masks of \cref{sec:iv_mask} cover. All groups give layers 0 to 6 about 20 to 25 times the mass of layers 7 to 13, on all 120 tasks. The same holds at the first denoising step (ratio 12.5 for the video queries and 13.7 for the action queries) and for the vague and specific instructions (ratios 16.6 to 21.4).

\begin{table}[h]
  \caption{Attention mass on the instruction by query group for the default instruction, averaged over the four denoising steps, all queries of an episode, and the 120 tasks, with 95\% bootstrap intervals over tasks. The last column gives the ratio of the two windows and the number of tasks on which layers 0 to 6 receive more. Masks hide the instruction tokens in the given layers. In layers 0 to 6 the mask covers all generation queries.}
  \label{tab:groups}
  \centering
  \footnotesize
  \setlength{\tabcolsep}{3pt}
  \begin{tabular}{lllll}
    \toprule
    Queries & L0-6 & L7-13 & Ratio (tasks) & Masked success \\
    \midrule
    State & 0.074 [0.070, 0.078] & 0.0030 [0.0029, 0.0032] & 24.3 (120) & \\
    Action & 0.075 [0.071, 0.078] & 0.0036 [0.0035, 0.0038] & 20.6 (120) & \\
    Action and state & 0.075 [0.071, 0.078] & 0.0036 [0.0034, 0.0038] & 20.7 (120) & 39.6\% in L7-13 \\
    Video & 0.071 [0.067, 0.075] & 0.0028 [0.0027, 0.0029] & 25.3 (120) & 11.2\% in L7-13 \\
    All & & & & 34.6\% in L0-6, 12.5\% in L7-13 \\
    \bottomrule
  \end{tabular}
\end{table}

\para{Success versus failure.} For each instruction type we keep the tasks on which one episode succeeded and the other failed, which gives 31 default, 17 vague, and 30 specific tasks. Pooling the three types by averaging within each task gives 55 tasks. On these tasks we compare the successful with the failed episode on 23 measures. They are the instruction mass in four layer windows, averaged over denoising steps and at the first step, the instruction's share relative to its token share in the same windows, the template mass, first-token mass, and text share of the attention output in layers 0 to 6, the instruction mass of the video and state queries in layers 0 to 6, the instruction share of the video queries in layers 0 to 6, the action guidance gap of \cref{eq:gap} at each of the four denoising steps, and the video guidance gap at the first step. Each measure is averaged over the first query, the first five queries, and the full episode, and tested with a sign test over tasks for each type and for the pooled tasks, which gives 276 tests. With a Bonferroni threshold of $1.8{\times}10^{-4}$, no test in the first query or the first five queries is significant. Two pooled tests over the full episode are ($p = 3.3{\times}10^{-5}$ each). Successful episodes show a lower instruction share for the video queries in layers 0 to 6 and a larger video guidance gap at the first denoising step. A failed episode continues past the point where a successful one ends, so full-episode averages of the two outcomes cover different phases of the task, and we do not interpret these two differences.

\begin{table}[h]
  \caption{Attention mass on the instruction per head in Nano, recorded with the default instruction on the 120 tasks over all requests. Mean is the head average over the layers of each window, and the largest head is the single head with the most instruction mass in the window, given with its layer and head index. The windows cover all 36 layers.}
  \label{tab:heads}
  \centering
  \small
  \begin{tabular}{lllll}
    \toprule
    & \multicolumn{2}{c}{Video queries} & \multicolumn{2}{c}{Action queries} \\
    Layers & Mean & Largest head & Mean & Largest head \\
    \midrule
    L0-6 & 0.071 & 0.28 (L3, h24) & 0.075 & 0.27 (L5, h8) \\
    L7-13 & 0.0028 & 0.030 (L10, h7) & 0.0036 & 0.018 (L10, h7) \\
    L14-20 & 0.00099 & 0.0059 (L14, h28) & 0.0011 & 0.011 (L17, h16) \\
    L21-27 & 0.00033 & 0.0013 (L21, h11) & 0.00032 & 0.0028 (L22, h23) \\
    L28-35 & 0.00019 & 0.00080 (L32, h6) & 0.00016 & 0.0023 (L32, h10) \\
    \bottomrule
  \end{tabular}
\end{table}

\para{Per-head attention.} In a separate run with the default instruction on the 120 tasks (240 episodes, 8{,}738 requests), we record for each of the 32 heads of every layer the attention mass that 256 evenly spaced video query rows and the 33 action query rows place on the instruction. Averaged over heads, this reproduces the profile of \cref{sec:iv_queries}, 0.071 for the video queries in layers 0 to 6 and 0.0028 in layers 7 to 13. The largest single head in layers 7 to 13 gives the instruction 0.030 of its attention for the video queries and 0.018 for the action queries, against 0.28 and 0.27 in layers 0 to 6. No head in layers 7 to 13 stands out by attending to the instruction (\cref{tab:heads}).

\section{Per-Task Results of Nano}
\label{app:pertask}

\begin{figure*}[p]
  \centering
  \includegraphics[width=\textwidth]{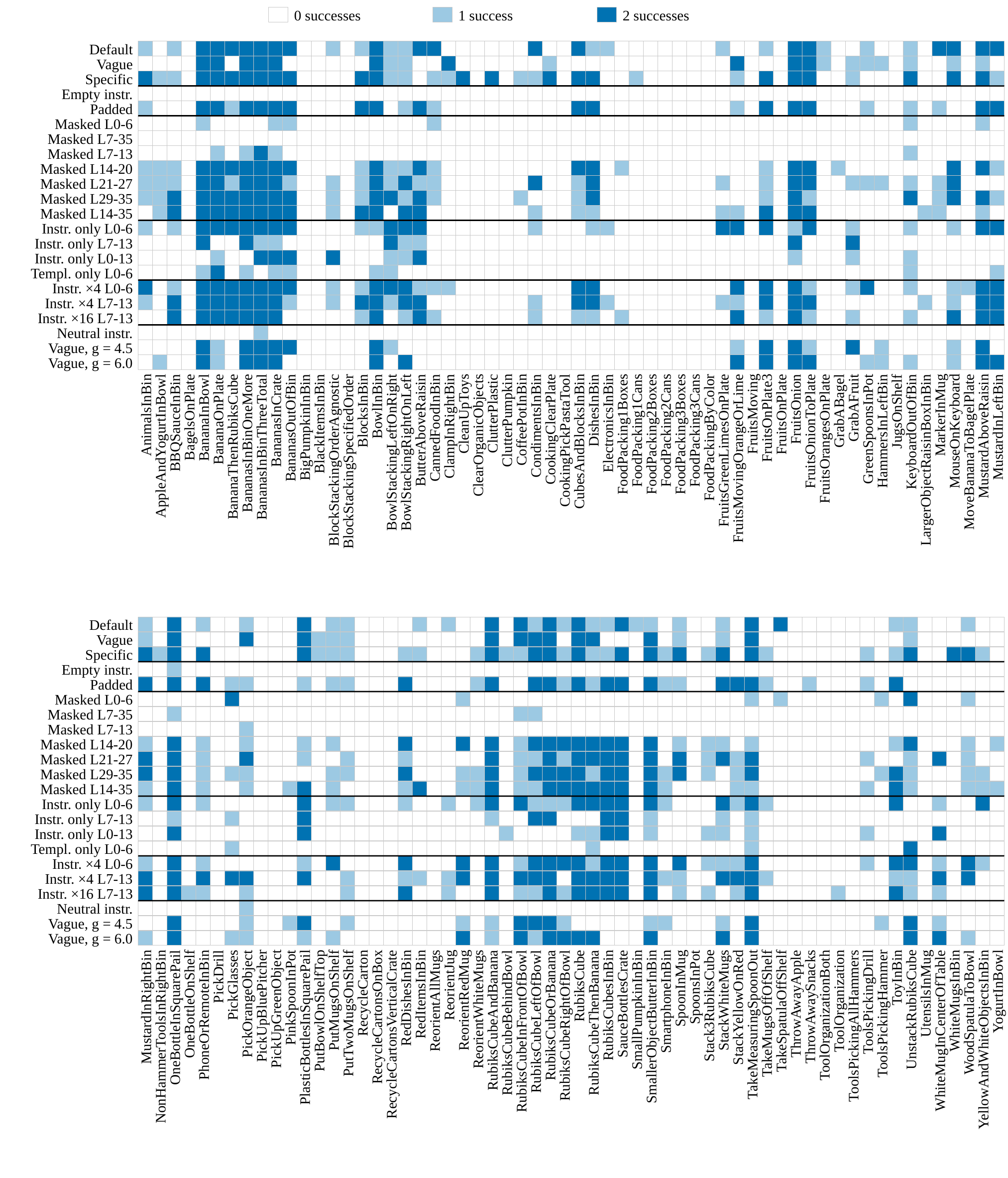}
  \caption{Successful episodes out of two for each RoboLab task (columns, alphabetical, with ``Task'' dropped from the names) and each condition of Cosmos 3 Nano (rows). Every condition was run on all 120 tasks.}
  \label{fig:app_pertask}
\end{figure*}

\Cref{fig:app_pertask} gives the number of successful episodes out of two for every task and for the conditions of Cosmos 3 Nano listed in its rows. The rows above the first line are the three instruction types, followed by the prompt variants, the masks of all text, the masks of the instruction or the template, attention steering, the neutral instruction, and the guidance scales for the vague instruction. The row totals give the success rates reported in \cref{tab:main} and in \cref{sec:iv}, except for attention steering, where the figure shows the first pair of episodes and \cref{sec:iv_steer} reports both pairs.

\section{Example Episodes of Nano}
\label{app:episodes}

\begin{figure*}[t]
  \centering
  \includegraphics[width=\textwidth]{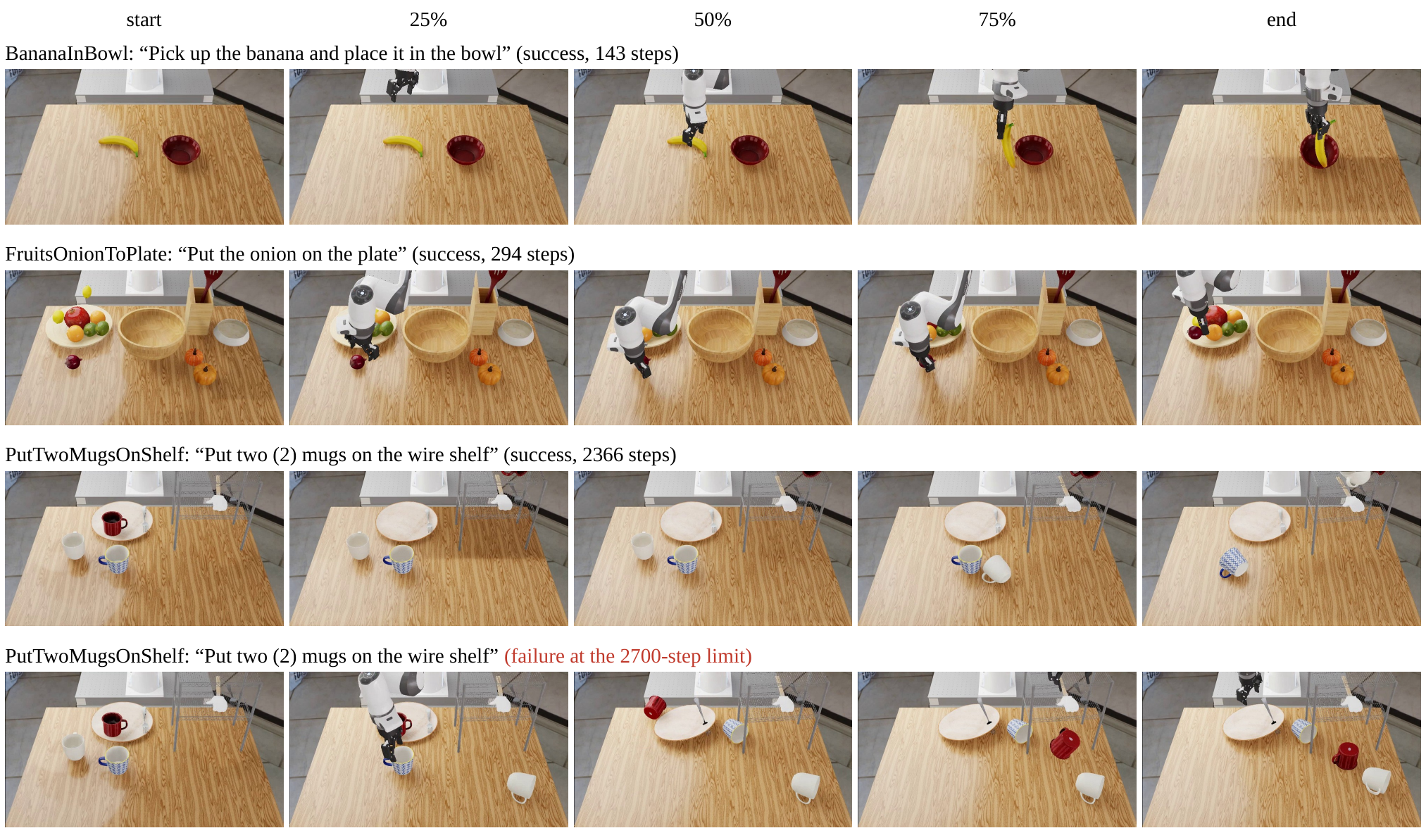}
  \caption{Four episodes of Cosmos 3 Nano with the default instruction, seen from a simulator camera that is not a policy input. Frames are taken at the start, at 25\%, 50\%, and 75\% of the episode, and at its end. The two bottom rows are the two episodes of the same task.}
  \label{fig:app_episodes}
\end{figure*}

\Cref{fig:app_episodes} shows four episodes of Cosmos 3 Nano with default instructions, seen from a simulator camera that the policy does not receive. The policy input consists of the wrist view and the two over-shoulder views. The first three episodes succeed. The last ends at the time limit without completing the task.

\begin{figure*}[t]
  \centering
  \includegraphics[width=\textwidth]{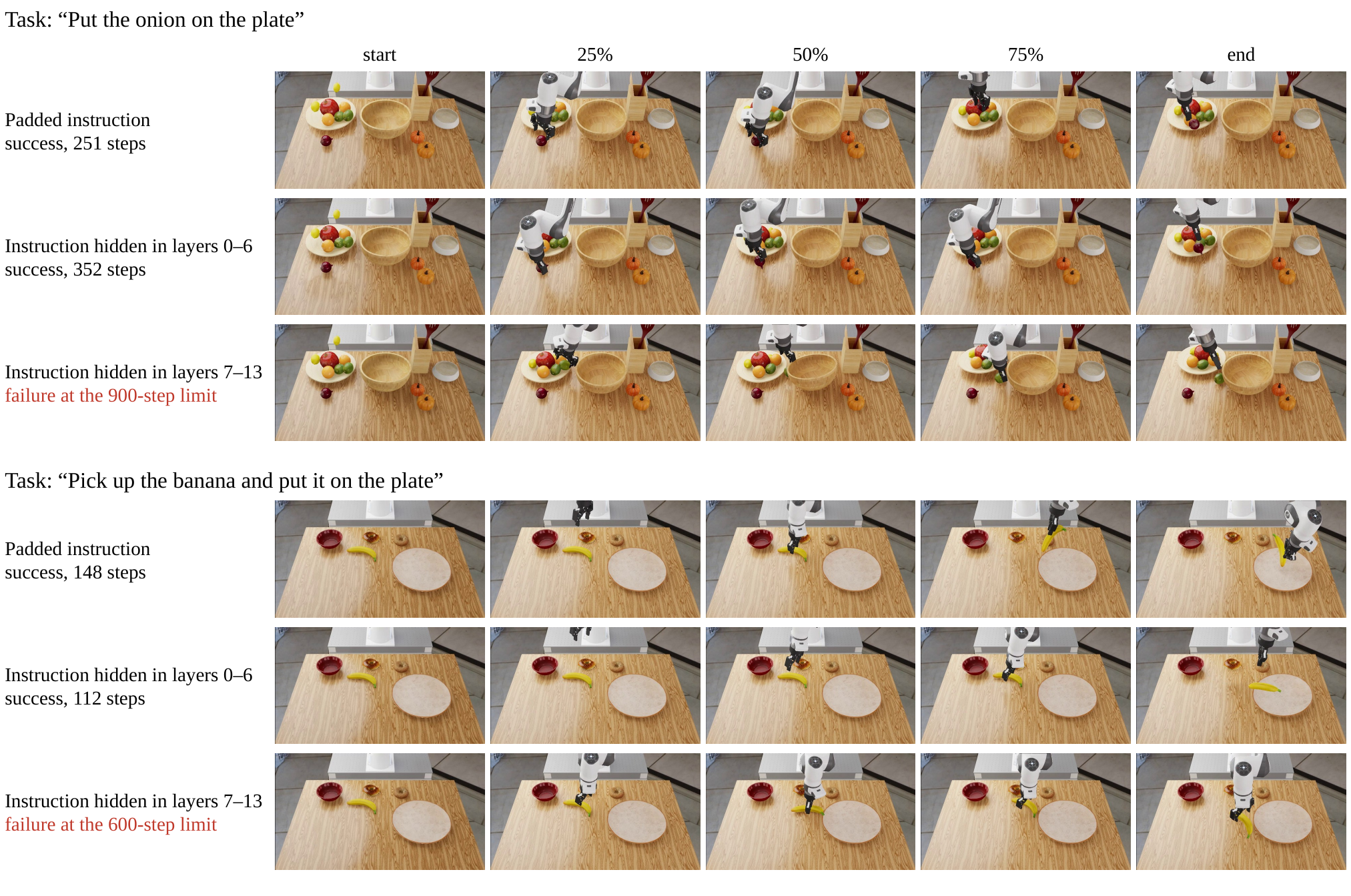}
  \caption{Cosmos 3 Nano on FruitsOnionToPlate and BananaOnPlate with the padded instruction and with the instruction tokens hidden in layers 0 to 6 or 7 to 13, seen from a simulator camera that is not a policy input. Frames are taken at the start, at 25\%, 50\%, and 75\% of the episode, and at its end.}
  \label{fig:app_qual}
\end{figure*}

\Cref{fig:app_qual} shows two tasks with the padded instruction and with the instruction tokens hidden in layers 0 to 6 or 7 to 13. On both tasks the episodes with the padded instruction and with the instruction hidden in layers 0 to 6 succeed, and the episodes with the instruction hidden in layers 7 to 13 reach the time limit without completing the task. On both tasks shown, the same holds for the second episode.

\section{Failure Classification}
\label{app:fail}

\begin{figure}[t]
  \centering
  \includegraphics[width=0.5\textwidth]{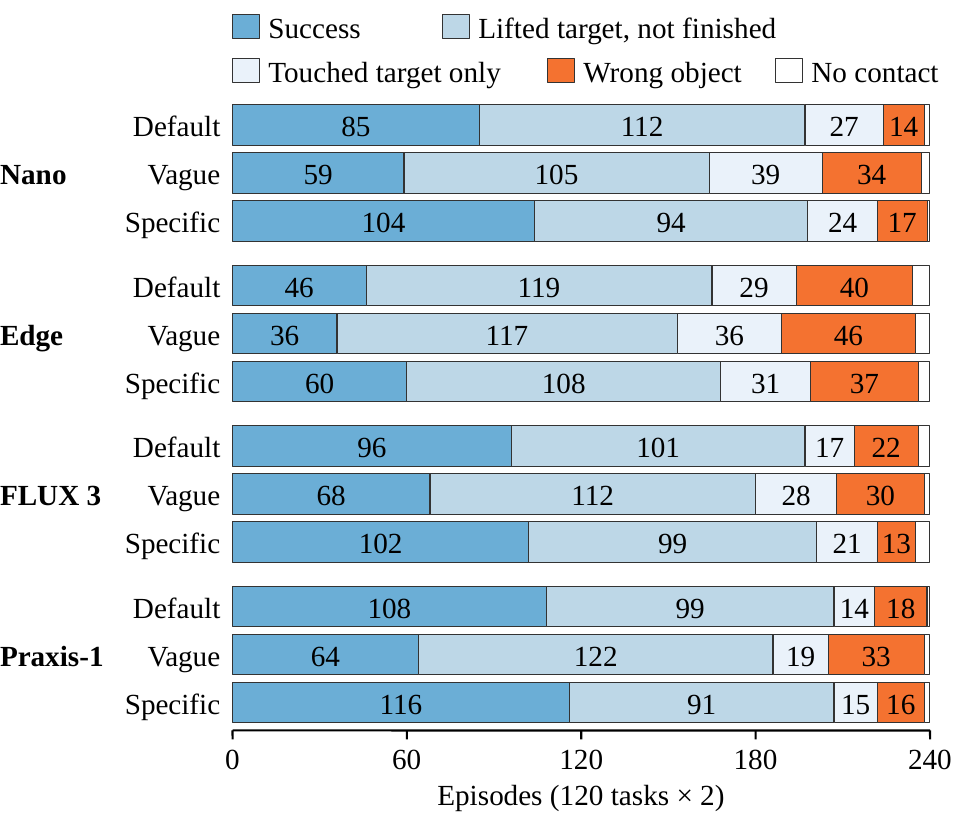}
  \caption{Outcome of the 240 episodes (120 tasks, two each) for each policy and instruction type. Lifted target: a target object rose at least 3~cm but the task was not completed. Touched target: the gripper contacted a target without lifting it. Wrong object: the gripper handled only objects that the task does not ask to move.}
  \label{fig:fail}
\end{figure}

We apply the same classification to the four policies. For each task we read the target objects from its definition: the objects that the success term and the subtask conditions require to be moved. Containers, surfaces, and the bottom block of a stack are reference objects. A target counts as lifted when its height rises at least 3~cm above its height at the first step, read from the per-step object poses that the benchmark records. Contacts come from the grasp and wrong-object events in the event log, which name the object in contact with the gripper. We do not use the benchmark's own wrong-object flag, because for tasks whose subtasks are written as a list its set of intended objects contains no object names and every contact is flagged. A failed episode is assigned to the first matching category: a target lifted, a target touched, another object touched or lifted, or none of these.

\Cref{fig:fail} shows the outcomes. Paired by task and environment index, wrong-object failures occur only with the vague instruction in 28 episodes and only with the default in 8 for Nano ($p = 0.001$), 21 and 15 for Edge, 16 and 8 for FLUX 3, and 17 and 2 for Praxis-1 ($p = 7{\times}10^{-4}$). Counted by task, they are more frequent with the vague instruction on 19 tasks and less frequent on 7 for Nano ($p = 0.03$), 17 and 12 for Edge, 12 and 6 for FLUX 3, and 14 and 2 for Praxis-1 ($p = 0.004$).

In successful default episodes of Cosmos 3 Nano the median of the largest rise of a target is 18.5~cm, and one episode stays below 3~cm. With thresholds of 1, 2, and 5~cm, its default instruction gives 129, 120, and 95 lifted failures, and the wrong-object count stays at 14. For Nano, five of the 34 wrong-object failures with the vague instruction come from instructions that could admit other objects (``Sort things by color'' and ``Stack everything in a tower''). Without them, 29 remain.

\para{Contacts with other objects.} The first-match order assigns a failure that touches both a target and another object to a target category. We therefore also count every failure in which the gripper handles an object that is neither a target nor a reference object. For Nano these are 76 failures with the default instruction, 62 of which also touch or lift a target, and 95 with the vague instruction, 65 of which touch or lift a target. With the vague instruction 30 of these touch no target, while the wrong-object category of \cref{fig:fail} holds 34, because it also contains four failures that handle only a reference object, the shelf of TakeSpatulaOffShelf and the bottom cube of Stack3RubiksCube. Paired by task and environment index, 42 episodes handle another object only with the vague instruction and 23 only with the default ($p = 0.025$). For FLUX 3 the counts are 95 and 120 (40 : 15, $p = 0.001$), for Edge 116 and 123 (35 : 28, $p = 0.45$), and for Praxis-1 84 and 90 (35 : 29, $p = 0.53$). No task contributes more than two of these changes, and for Nano the count rises on 29 tasks and falls on 15. Among episodes in which Nano lifts a target, 43\%, 36\%, and 52\% succeed with the default, vague, and specific instructions.

\para{Specific instructions.} Specific instructions help in different ways. For Nano and Edge they do not significantly change wrong-object failures and turn lifted failures into successes (36 against 18 changes the other way, $p = 0.02$, and 21 against 8, $p = 0.024$). For FLUX 3 they reduce wrong-object failures (4 against 13, $p = 0.049$) and do not significantly change lifted failures (25 against 19, $p = 0.45$). For Praxis-1 neither count changes clearly (wrong-object failures 6 against 8, $p = 0.79$, lifted failures to successes 23 against 16, $p = 0.34$). Removing goal information thus makes Nano, FLUX 3, and Praxis-1 pick the wrong object more often, and added detail helps the two Cosmos 3 policies finish and FLUX 3 choose.

\para{Attention steering.} Paired by task and environment index with the default evaluation of Nano, raising the attention on the instruction fourfold in layers 7 to 13 turns 29 lifted failures into successes and 17 successes into lifted failures ($p = 0.10$). Wrong-object failures go from 14 to 17 (9 against 6 changes, $p = 0.61$). Fourfold in layers 0 to 6 gives 28 against 16 ($p = 0.10$) and 15 wrong-object failures. Sixteenfold in layers 7 to 13 gives 20 against 23 for lifted failures and raises wrong-object failures to 23 (16 against 7 changes, $p = 0.09$). Moderate steering thus acts on whether the policy finishes after lifting a target, and the strongest factor tends to change which object it grasps.

\section{Edge, FLUX 3, and Praxis-1: Setup and Instruction Types}
\label{app:spec_vague}
For FLUX 3 we serve the BF16 root package of the released DROID policy, which its model card lists as the base recipe (four sampling steps with guidance), and disable graph compilation of the transformer, which does not start in our environment. With default instructions Edge and FLUX 3 reach 19.2\% [12.9, 25.8] and 40.0\% [32.1, 48.3]. With vague and specific instructions Edge reaches 15.0\% and 25.0\% (15 : 20 and 22 : 10 tasks against default, $p = 0.50$ and $0.050$). NVIDIA reports 22.9\% for Edge, and Black Forest Labs reports 41.6\% for the base policy served in BF16, averaged over six seeds. For Praxis-1 we serve the released DROID checkpoint with the inference code of its developer. Its action expert has eight cross-attention layers, which read the hidden states after encoder blocks 0, 2, 4, 6, 7, 9, 11, and 13, so in window 2 the action queries read blocks 7, 9, 11, and 13 and no layer of the expert reads blocks 8, 10, and 12. With default instructions it reaches 45.0\% [37.1, 52.9], and its developers report 46.25\% over 1{,}200 episodes, ten per task \citep{gupta2026praxis1}. Specific instructions succeed on more tasks than vague ones for all four policies of \cref{sec:others}. Counting tasks with more and fewer successes under the specific instruction, the counts are 41 : 8 for Nano ($p < 10^{-5}$), 35 : 13 for FLUX 3 ($p = 0.002$), 26 : 13 for Edge ($p = 0.053$), and 43 : 11 for Praxis-1 ($p = 1{\times}10^{-5}$).

\para{FLUX 3 masks by window.} Hiding the text keys from all non-text queries in seven blocks of the conditional branch gives 15.0\% in blocks 7 to 13 (1 : 44 tasks, $p = 3{\times}10^{-12}$), 27.9\% in blocks 14 to 20 (7 : 29, $p = 3{\times}10^{-4}$), 30.4\% in blocks 21 to 27 (13 : 31, $p = 0.01$), and 35.0\% in blocks 0 to 6 (10 : 20, $p = 0.10$). As in Nano the second window matters most, and in FLUX 3 the later windows also matter. Hiding only the five chat tokens that follow the instruction in blocks 7 to 13 leaves 36.7\% (11 : 18 tasks, $p = 0.26$), and hiding all text there lowers success further than hiding the instruction tokens alone (15.0\% against 25.4\%, 5 : 24 tasks, $p = 6{\times}10^{-4}$).

\begin{figure*}[t]
  \centering
  \includegraphics[width=\textwidth]{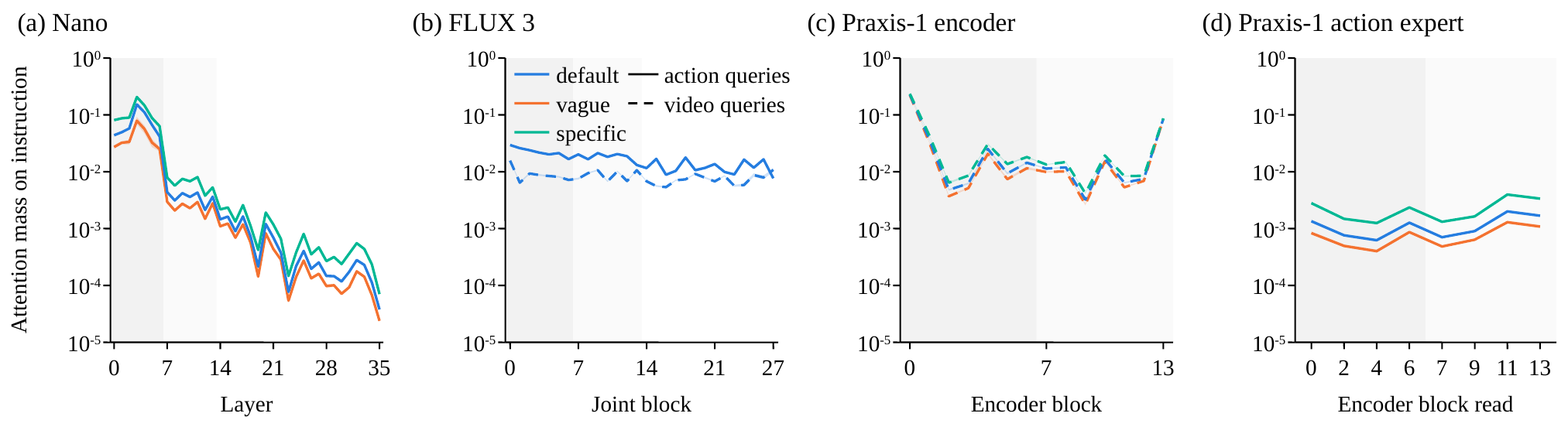}
  \caption{Attention mass on the instruction tokens, averaged over heads and queries, on a log scale, with 95\% bootstrap intervals over tasks (over instructions for FLUX 3), mostly narrower than the lines. (a) Noisy action queries of Cosmos 3 Nano at each generation layer, all queries of the evaluation, as in \cref{fig:layers}a. (b) Action and video queries of FLUX 3 at each joint block, replayed default requests (\cref{tab:flux_attn}) averaged over the four denoising steps, default instructions only. (c) Noised video queries of the 14 encoder blocks of Praxis-1 and (d) action queries of the 8 cross-attention layers of its action expert, labeled with the encoder block each layer reads, averaged over the conditional passes of all action chunks. Tasks that share an instruction text count once in (c) and (d). Shading marks windows 1 and 2.}
  \label{fig:app_attn_models}
\end{figure*}

\para{FLUX 3 attention.} We record attention by replaying requests logged during the default evaluation through the same serving code, eight requests per instruction (918 requests, 115 instructions). The replayed actions equal the logged ones exactly. In each joint block of the conditional branch we record, for the 33 action and state queries and for 256 video queries drawn at random, the attention mass on each text position. After the chat template the instructions occupy 4 to 18 tokens (median 8), the template 8 tokens, and padding the rest of the 80 text positions. \Cref{tab:flux_attn} averages the per-block medians over the windows used for masking. Averaged over the four denoising steps and then over instructions (\cref{fig:app_attn_models}b), the action queries place 0.023 of their mass on the instruction in window 1 and 0.018 in window 2, and the video queries 0.009 in both.

\begin{table}[h]
  \caption{Attention mass on the text positions in FLUX 3, first denoising step, median over 918 replayed requests per block, averaged over each window of seven joint blocks.}
  \label{tab:flux_attn}
  \centering
  \small
  \begin{tabular}{llcccc}
    \toprule
    Queries & Part & 0-6 & 7-13 & 14-20 & 21-27 \\
    \midrule
    Action & Instruction & 0.029 & 0.024 & 0.016 & 0.015 \\
           & Template    & 0.133 & 0.116 & 0.104 & 0.124 \\
           & Padding     & 0.371 & 0.322 & 0.276 & 0.213 \\
    Video  & Instruction & 0.015 & 0.013 & 0.009 & 0.009 \\
           & Template    & 0.030 & 0.036 & 0.032 & 0.020 \\
           & Padding     & 0.136 & 0.153 & 0.162 & 0.142 \\
    \bottomrule
  \end{tabular}
\end{table}

\para{Praxis-1 attention.} In the evaluations with each instruction type we record, in both conditional passes of every action chunk, the attention mass that the query groups of the encoder and the cross-attention queries of the action expert place on the instruction tokens (\cref{fig:app_attn_models}c, d). The noised video queries of the encoder place 0.23 of their mass on the instruction in block 0, 0.003 to 0.037 in blocks 1 to 12, and 0.09 in block 13. Window 1 thus receives 2.3 times the mass of window 2 (0.046 against 0.020, larger on all 108 tasks whose three instructions identify them), and without block 0 it receives less (0.016, smaller on all 108 tasks). The action queries of the expert place 0.06\% to 0.2\% of their mass on the instruction and 94\% on the frame tokens. Specific instructions carry 2.14 times as many tokens as default ones and receive 1.09 times the mass of the encoder video queries in each window (107 : 1 and 106 : 2 tasks) and 1.98 times the mass of the expert action queries (108 : 0). Hiding the instruction from all queries lowers success to 0.4\% in window 1 and 7.5\% in window 2 (\cref{tab:others}).

\section{Instruction Switching Results of Nano}
\label{app:switch}
\Cref{tab:switch} lists the conditions of \cref{sec:iv_switch} with comparisons counted over the 80 ordered pairs and over the 37 tasks B, where the pairs that share a task B are averaged first. Hiding the instruction tokens in layers 0 to 6 from step 64 on gives 50.6\%, and the comparisons over tasks B agree with those over pairs.

\begin{table}[h]
  \caption{Switching from the instruction of task A to that of task B at step 64, scored by the success condition of B (80 pairs, two episodes each). Each comparison gives the number of units with more and fewer successes than the condition in the second column, with a two-sided sign test. Masks hide the instruction tokens from step 64 on.}
  \label{tab:switch}
  \centering
  \small
  \begin{tabular}{lrlll}
    \toprule
    Condition & Succ.\ (\%) & Against & 80 pairs & 37 tasks B \\
    \midrule
    B throughout & 55.6 & & & \\
    A throughout & 6.9 & B throughout & 5 : 60, $p = 5{\times}10^{-13}$ & 3 : 25, $p = 3{\times}10^{-5}$ \\
    Switch at 64 & 56.9 & B throughout & 27 : 23, $p = 0.67$ & 14 : 15, $p = 1$ \\
    Switch at 64 & & A throughout & 55 : 2, $p = 2{\times}10^{-14}$ & 28 : 2, $p = 9{\times}10^{-7}$ \\
    Switch, mask L7-13 & 11.2 & switch & 3 : 54, $p = 4{\times}10^{-13}$ & 1 : 28, $p = 1{\times}10^{-7}$ \\
    Switch, mask L7-13 & & A throughout & 11 : 3, $p = 0.057$ & 7 : 3, $p = 0.34$ \\
    Switch, mask L0-6 & 50.6 & switch & 22 : 30, $p = 0.33$ & 12 : 14, $p = 0.85$ \\
    \bottomrule
  \end{tabular}
\end{table}

\Cref{tab:switch_objects} classifies each episode by the objects it lifts, with the rule of \cref{app:fail} (a target rises at least 3~cm). Targets of A are read from the configuration of task A. No episode lifts any target before step 64, the earliest first lift is at step 70, so every lift in the switch conditions happens after the switch. Paired by pair and environment index, a target of B is lifted with the layer 7 to 13 mask and not after the switch alone in 0 episodes and the reverse in 74 ($p = 1{\times}10^{-22}$). Only targets of A are lifted in 38 against 1 episodes ($p = 2{\times}10^{-10}$), and no target in 39 against 2 ($p = 8{\times}10^{-10}$). The layer 0 to 6 mask differs from the switch alone in none of these counts ($p \geq 0.15$).

\begin{table}[h]
  \caption{Objects lifted in the 160 episodes of each switching condition and of the evaluation of B with its own instruction. A and B: some target of the task rose at least 3~cm.}
  \label{tab:switch_objects}
  \centering
  \small
  \begin{tabular}{lrrrrrr}
    \toprule
    Condition & Success & B lifted & A only & B only & Both & Neither \\
    \midrule
    B throughout & 89 & 153 & 1 & 140 & 13 & 6 \\
    A throughout & 11 & 27 & 106 & 7 & 20 & 27 \\
    Switch at 64 & 91 & 134 & 10 & 90 & 44 & 16 \\
    Switch, mask L7-13 & 18 & 60 & 47 & 26 & 34 & 53 \\
    Switch, mask L0-6 & 81 & 126 & 10 & 82 & 44 & 24 \\
    \bottomrule
  \end{tabular}
\end{table}

\para{Targets of A after the switch.} Of the 54 episodes that lift a target of A after the switch, 27 still complete B. Paired by pair and environment index, a target of A is lifted after the switch and not with B from the start in 44 episodes, and the reverse in 4 ($p = 2{\times}10^{-9}$, and 23 : 2 tasks B in \cref{sec:iv_switch}). The first lift of a target of A occurs at step 71 at the earliest, by step 96 in 21 of the 54 episodes and by step 128 in 36. Of the 44 episodes that lift targets of both tasks, 38 lift a target of A first. Among episodes that lift a target of B, the median step of the first such lift is 330 after the switch and 162 with B from the start. Success on B without lifting any target of A is 53.8\% with B from the start, 40.0\% after the switch, 34.4\% with the layer 0 to 6 mask, and 4.4\% with the layer 7 to 13 mask.

\section{Additional Intervention Results of Nano}
\label{app:iv}

\para{Steering definition.}
\label{app:steer}
In the conditional branch, at each selected layer, the attention of generation query $i$ to text or generation key $j$ becomes
\begin{equation}
  \label{eq:steer}
  \alpha_{ij} = \frac{\exp(s_{ij} + b_j)}{\sum_{j'} \exp(s_{ij'} + b_{j'})},
  \qquad
  b_j = \mathbf{1}[j \in \mathcal{I}] \ln f,
\end{equation}
where $s_{ij}$ is the unmodified attention logit from \cref{eq:attn} and $\mathcal{I}$ is the set of instruction positions as in \cref{eq:mask}. This multiplies the unnormalized weights on the instruction tokens by $f$ and renormalizes over all keys, as in post-hoc attention steering of language models \citep{zhang2024pasta}, here applied to all heads of the selected layers. All other layers and the unconditional branch are unchanged.

\begin{figure}[!htb]
  \centering
  \includegraphics[width=0.5\textwidth]{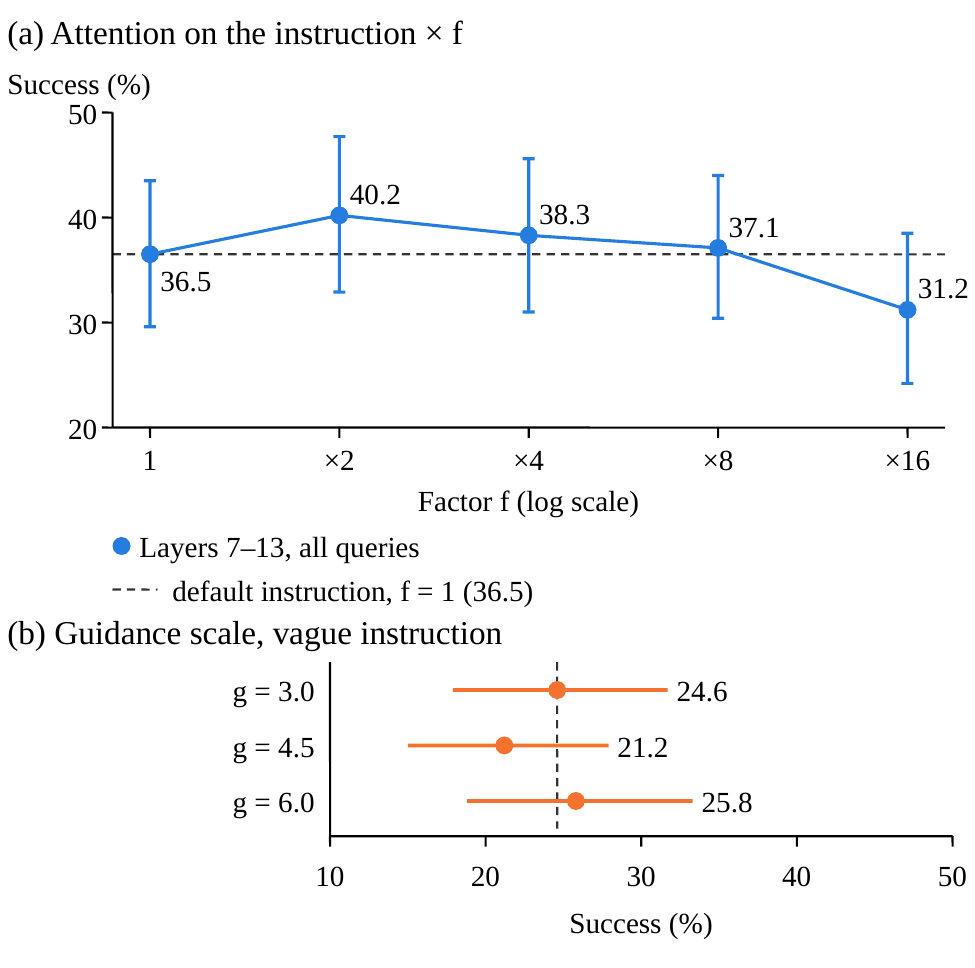}
  \caption{Success of Cosmos 3 Nano on all 120 tasks with 95\% intervals from a bootstrap over tasks. (a) Success against the factor $f$ on the attention to the instruction tokens (\cref{eq:steer}) of all generation queries in layers 7 to 13, on a log scale, over 480 episodes per point (two pairs of episodes per task). (b) Vague instruction at guidance scale $g$ (\cref{eq:cfg}), 240 episodes per point. The dashed lines mark the unmodified condition, the default instruction over the same 480 episodes in (a) and the vague instruction at $g = 3$ in (b).}
  \label{fig:iv}
\end{figure}

At the first denoising step, averaged over the first 256 generation queries and all heads, a steering factor of 4 raises the median attention mass on the instruction in layer 7 from 0.22\% to 0.85\%, and a factor of 16 raises it to 3.3\%. In layer 0 a factor of 4 raises it from 2.5\% to 8.6\%. \Cref{fig:iv}a shows success for each factor in layers 7 to 13 (\cref{sec:iv_steer}). With one pair of episodes per task, a factor of 4 in layers 0 to 6 gives 39.2\% (26 : 17 tasks against the default instruction at 35.4\%, $p = 0.22$), and for the video queries alone in layers 7 to 13 38.8\% (20 : 14, $p = 0.39$).

\para{Interchange.}
\label{app:med}
For each denoising step, before the conditional forward pass with the instruction of A, we run the conditional forward pass with the instruction of B on the same noisy video and action input. The B tokens are packed at the multimodal rotary offset of the A tokens, so the generation positions of both passes match. In the video replacement, the output of layer $L$ at the 3{,}060 video positions of the A pass is replaced by that of the B pass at the same layer, for $L = 13$ or $L = 6$. In the text replacement, the action and state queries of every layer of the A pass attend to the text keys and values of the B pass and to the generation keys and values of the A pass, and the video queries are unchanged. The unconditional branch is unchanged in all conditions. In the offset control, the policy receives the instruction of B from the start, packed at the offset of A, and reaches 63.8\% on B (25 : 14 pairs against B unshifted, $p = 0.11$), so the position shift does not lower success. With A and B set to the same instruction, both replacements reproduce the unmodified pass exactly (maximum difference 0 over 24 and 26 requests). The four conditions cover 19{,}188 requests without a recorded error. Pairs, episodes, and the scoring on task B are as in \cref{app:switch}. In the restricted text replacements only the listed layers change: the video queries of layers 7 to 13 or of layers 0 to 6, or the action and state queries of layers 7 to 13, attend to the text keys and values of the B pass and to the generation keys and values of the A pass. \Cref{tab:med_objects} classifies each episode by the objects it lifts, with the rule of \cref{app:fail}.

\begin{table}[h]
  \caption{Objects lifted in the 160 episodes of each interchange condition on task B, with the instruction of A given throughout unless noted. A and B: some target of the task rose at least 3~cm. Success is scored on B.}
  \label{tab:med_objects}
  \centering
  \small
  \begin{tabular}{lrrrrrr}
    \toprule
    Condition & Success & B lifted & A only & B only & Both & Neither \\
    \midrule
    B throughout & 89 & 153 & 1 & 140 & 13 & 6 \\
    A throughout & 11 & 27 & 106 & 7 & 20 & 27 \\
    B throughout, offset of A & 102 & 144 & 3 & 130 & 14 & 13 \\
    \midrule
    Video output of B after L13 & 97 & 141 & 2 & 126 & 15 & 17 \\
    Video output of B after L6 & 9 & 33 & 107 & 10 & 23 & 20 \\
    Action text of B, all layers & 8 & 37 & 103 & 12 & 25 & 20 \\
    \midrule
    Video text of B, L0-6 & 10 & 33 & 100 & 7 & 26 & 27 \\
    Video text of B, L7-13 & 95 & 136 & 3 & 120 & 16 & 21 \\
    Action text of B, L7-13 & 7 & 35 & 104 & 7 & 28 & 21 \\
    \bottomrule
  \end{tabular}
\end{table}

\Cref{tab:med_cmp} lists the interchange conditions of the three policies with comparisons counted over the 80 ordered pairs and over the 37 tasks B, where the pairs that share a task B are averaged first.

\begin{table}[h]
  \caption{Interchange on task B with the instruction of A given throughout, scored by the success condition of B (80 pairs, two episodes each). Each comparison gives the number of units with more and fewer successes than the condition in the third column, with a two-sided sign test.}
  \label{tab:med_cmp}
  \centering
  \small
  \begin{tabular}{lrlll}
    \toprule
    Condition & Succ.\ (\%) & Against & 80 pairs & 37 tasks B \\
    \midrule
    \multicolumn{5}{l}{\textit{Nano}} \\
    B throughout & 55.6 & & & \\
    A throughout & 6.9 & & & \\
    Video output of B after L13 & 60.6 & B throughout & 22 : 15, $p = 0.32$ & 11 : 9, $p = 0.82$ \\
    Video output of B after L13 & & A throughout & 59 : 3, $p = 2{\times}10^{-14}$ & 29 : 2, $p = 5{\times}10^{-7}$ \\
    Video output of B after L6 & 5.6 & B throughout & 3 : 60, $p = 9{\times}10^{-15}$ & 2 : 26, $p = 3{\times}10^{-6}$ \\
    Action text of B, all layers & 5.0 & B throughout & 2 : 61, $p = 4{\times}10^{-16}$ & 1 : 26, $p = 4{\times}10^{-7}$ \\
    Video text of B, L7-13 & 59.4 & B throughout & 23 : 17, $p = 0.43$ & 14 : 11, $p = 0.69$ \\
    Video text of B, L7-13 & & A throughout & 60 : 1, $p = 5{\times}10^{-17}$ & 28 : 0, $p = 7{\times}10^{-9}$ \\
    Video text of B, L0-6 & 6.2 & B throughout & 4 : 60, $p = 7{\times}10^{-14}$ & 4 : 27, $p = 3{\times}10^{-5}$ \\
    Action text of B, L7-13 & 4.4 & B throughout & 2 : 62, $p = 2{\times}10^{-16}$ & 1 : 28, $p = 1{\times}10^{-7}$ \\
    \midrule
    \multicolumn{5}{l}{\textit{Praxis-1}} \\
    B throughout & 62.5 & & & \\
    A throughout & 11.3 & & & \\
    Video output of B after block 13 & 60.0 & B throughout & 16 : 19, $p = 0.74$ & 9 : 12, $p = 0.66$ \\
    Video output of B after block 13 & & A throughout & 53 : 2, $p = 9{\times}10^{-14}$ & 26 : 2, $p = 3{\times}10^{-6}$ \\
    Video output of B after block 6 & 13.8 & B throughout & 4 : 55, $p = 2{\times}10^{-12}$ & 2 : 26, $p = 3{\times}10^{-6}$ \\
    \midrule
    \multicolumn{5}{l}{\textit{FLUX 3}} \\
    B throughout & 58.1 & & & \\
    A throughout & 9.4 & & & \\
    Video output of B after block 13 & 45.0 & B throughout & 10 : 29, $p = 0.003$ & 6 : 10, $p = 0.45$ \\
    Video output of B after block 13 & & A throughout & 38 : 2, $p = 1{\times}10^{-9}$ & 23 : 1, $p = 3{\times}10^{-6}$ \\
    Video output of B after block 6 & 10.6 & B throughout & 3 : 51, $p = 3{\times}10^{-12}$ & 3 : 22, $p = 2{\times}10^{-4}$ \\
    \bottomrule
  \end{tabular}
\end{table}

\para{Template order.}
\label{app:reorder}
The reordered prompt keeps the chat header and the appended tokens and places the description template before the instruction, which ends with a period. In each request we locate the instruction tokens and mask either the template, which now lies between the chat header and the instruction (74 tokens), or every position after the instruction (8 tokens: the closing period and the chat tokens that end the user turn and open the assistant turn), in layers 0 to 6 of the conditional branch as in \cref{app:impl}. Over the 120 tasks the reordered prompt gives 72 of 240 successes (30.0\%), the template mask 67 (27.9\%), and the mask after the instruction 39 (16.2\%). Against the default instruction these are 16 : 24 ($p = 0.27$), 12 : 25 ($p = 0.047$), and 7 : 41 tasks ($p = 6{\times}10^{-7}$). The template mask of the reordered prompt is above the template mask of the original order (6.3\%) on 42 tasks and below it on 3 ($p = 9{\times}10^{-10}$). Under the mask after the instruction, 50 episodes touch the target without lifting it, against 27 under the default instruction (17 : 40 episodes in this category under only one of the two, $p = 0.003$).

\para{Guidance for vague instructions.}
\label{sec:iv_cfg}
Vague instructions shrink the difference between the conditional and unconditional predictions (\cref{sec:attn}), and larger guidance scales have been used to strengthen language conditioning in other robot policies \citep{fang2026vision,zhan2026stable}. Raising the scale in \cref{eq:cfg} from 3.0 to 4.5 or 6.0 for the vague instructions gives 21.2\% and 25.8\% against 24.6\% (11 : 18 tasks, $p = 0.27$, and 12 : 13, $p = 1$, \cref{fig:iv}b), so stronger guidance does not recover the loss.

\section{Predictions of Nano on Real-Robot DROID Recordings}
\label{app:droid}
To test the pattern of \cref{sec:iv_queries} on real images, we send recorded DROID episodes \citep{khazatsky2024droid} to the Cosmos 3 Nano server. From the first data chunk of the LeRobot release of DROID 1.0.1 we keep the 791 successful episodes that have an instruction and sample 200 of them with a fixed seed. At every 32nd step of an episode we send its three camera frames, joint and gripper state, and first recorded instruction in the request format of the RoboLab client, which gives 1{,}577 requests with 197 distinct instructions. The error of a request is the Euclidean distance over the seven joints between the 32 predicted joint targets and the recorded joint commands of the same steps, averaged over the steps. We average it over the requests of each episode and compare conditions by sign tests over the 200 episodes. Repeating a request returns identical actions.

With the default prompt the error is 0.509 rad. Hiding the instruction from the video queries in layers 7 to 13 raises it to 0.540 (higher on 131 episodes and lower on 69, $p = 1.4{\times}10^{-5}$). Hiding it from the action queries in the same layers gives 0.512 (103 : 97, $p = 0.72$), and hiding it from all queries in layers 0 to 6 gives 0.513 (114 : 86, $p = 0.056$). Replacing the instruction of each episode with that of another episode moves the predicted joints by 0.582 rad, averaged over the steps, and by 0.444 when the video queries cannot read the instruction in layers 7 to 13 (smaller on 172 of the 200 episodes, $p = 2{\times}10^{-26}$).

Holding the current joint angles for all 32 steps gives an error of 0.447. The policy has the lower error on 6\%, 21\%, 46\%, and 70\% of the requests in the four quartiles of recorded motion, from least to most. On the half of the requests with more motion, the policy gives 0.530 against 0.614 for holding (lower on 143 of 198 episodes). There, hiding the instruction from the video queries in layers 7 to 13 gives 0.570 (116 : 82, $p = 0.019$), hiding it from the action queries gives 0.533 (102 : 96, $p = 0.72$), and hiding it in layers 0 to 6 gives 0.537 (108 : 90, $p = 0.23$).

\end{document}